\pdfoutput=1

\documentclass[10pt,twocolumn,letterpaper]{article}

\usepackage[pagenumbers]{preprint} %

\newif\ifmarked \markedfalse
\newif\ifredmarks \redmarksfalse

\ifmarked\definecolor{mblue}{RGB}{0,47,135}\else\definecolor{mblue}{gray}{0}\fi
\newcommand{\rBare}{\textcolor{mblue}{Prefix}}
\newcommand{\rBareE}{\textcolor{mblue}{Prefix + empty answer}}
\newcommand{\rFrac}{\textcolor{mblue}{Fraction}}
\newcommand{\rThou}{\textcolor{mblue}{Grid}}
\newcommand{\rThouYX}{\textcolor{mblue}{Grid y-first}}
\newcommand{\rPix}{\textcolor{mblue}{Pixel}}
\newcommand{\rList}{\textcolor{mblue}{List}}
\newcommand{\rNat}{\textcolor{mblue}{Cookbook prompt}}
\newcommand{\rNatE}{\textcolor{mblue}{Cookbook prompt + empty answer}}

\usepackage{colortbl}
\definecolor{cTask}{RGB}{220,234,247}
\definecolor{cEx}{RGB}{218,240,224}
\definecolor{cFmt}{RGB}{252,235,212}
\definecolor{cEmpty}{RGB}{234,226,246}
\definecolor{cLabel}{RGB}{250,214,224}
\definecolor{cScale}{RGB}{200,236,234}
\definecolor{cNeutral}{gray}{0.90}
\DeclareRobustCommand{\rowchip}[1]{{\def\chipc{cNeutral}%
  \ifx#1\rNatE\def\chipc{cEmpty}\fi\ifx#1\rBareE\def\chipc{cEmpty}\fi\ifx#1\rList\def\chipc{cEx}\fi
  \ifx#1\rFrac\def\chipc{cFmt}\fi\ifx#1\rThou\def\chipc{cFmt}\fi\ifx#1\rThouYX\def\chipc{cFmt}\fi\ifx#1\rPix\def\chipc{cFmt}\fi
  \chipbox{\chipc}{#1}}}
\DeclareRobustCommand{\chipbox}[2]{{\setlength{\fboxsep}{0.9pt}\colorbox{#1}{\strut#2}}}
\newcommand{\chiprows}{\let\chipNat\rNat\let\chipNatE\rNatE\let\chipList\rList\let\chipFrac\rFrac
  \let\chipThou\rThou\let\chipThouYX\rThouYX\let\chipPix\rPix\let\chipBare\rBare\let\chipBareE\rBareE
  \def\rNat{\cellcolor{cNeutral}\chipNat}\def\rNatE{\cellcolor{cEmpty}\chipNatE}\def\rList{\ifvmode\cellcolor{cEx}\chipList\else\chipbox{cEx}{\chipList}\fi}%
  \def\rFrac{\cellcolor{cFmt}\chipFrac}\def\rThou{\cellcolor{cFmt}\chipThou}\def\rThouYX{\cellcolor{cFmt}\chipThouYX}\def\rPix{\cellcolor{cFmt}\chipPix}%
  \def\rBare{\cellcolor{cNeutral}\chipBare}\def\rBareE{\cellcolor{cEmpty}\chipBareE}}

\definecolor{capBuilt}{RGB}{150,208,150}%
\definecolor{capPrompt}{RGB}{214,238,206}%
\definecolor{capNone}{gray}{0.93}%
\definecolor{capKept}{RGB}{214,238,206}%
\definecolor{capLost}{RGB}{248,196,190}%
\definecolor{capLostBig}{RGB}{232,120,110}%
\definecolor{capGrey}{gray}{0.92}%
\definecolor{capGreyText}{gray}{0.42}%
\usepackage{pifont}%
\usepackage{capt-of}
\newcommand{\mtag}[1]{\ifmarked\leavevmode\marginpar{\raggedright\tiny\sffamily\color{mblue}#1}\fi}
\newenvironment{newtext}[1]{\par\mtag{#1}\color{mblue}\ignorespaces}{\par}

\newcounter{oldtext}

\newif\ifpointing
\pointingtrue%
\ifpointing
  \newcommand{\runModels}{Gemma~4 E2B and E4B and Qwen3.5-2B and 9B}
  
  \newcommand{\sizeRange}{2B to 9B}
  \newcommand{\nTrain}{49{,}990}
  
  \newcommand{\trainHours}{7.9 to 13.0}
  \newcommand{\trainPct}{0.87\% to 1.59\%}
  \newcommand{\nCoord}{1{,}001}
  \newcommand{\coordMax}{1000}
  \newcommand{\promptForm}{\texttt{point: <target>}}

  \newcommand{\axisOrder}{the horizontal axis first}

\else
  \newcommand{\runModels}{five Gemma~4 and four Qwen3.x models}
  
  \newcommand{\sizeRange}{2B to 35B}
  \newcommand{\nTrain}{49{,}776}
  
  \newcommand{\trainHours}{7.4 to 23.6}
  \newcommand{\trainPct}{0.12\% to 1.59\%}
  \newcommand{\nCoord}{1{,}024}
  \newcommand{\coordMax}{1023}
  \newcommand{\promptForm}{the request plus a family-specific JSON line}

  \newcommand{\axisOrder}{the vertical axis first for Gemma~4 and the horizontal axis first for Qwen}

\fi
\space%
\usepackage{placeins}
\usepackage{overpic}
\usepackage{float}
\usepackage{tabularx}
\usepackage{array}
\newsavebox{\sOneBox}
\newsavebox{\sFiveBox}
\newsavebox{\sSevenBox}
\newsavebox{\sEightBox}
\definecolor{codebg}{gray}{0.93}\definecolor{digcol}{HTML}{1F5FA8}\definecolor{fencebg}{HTML}{FFF2B3}
\newcommand{\dg}[1]{\textcolor{digcol}{#1}}
\newcommand{\tk}[1]{{\setlength{\fboxsep}{1.1pt}\setlength{\fboxrule}{0.4pt}\fcolorbox{gray!55}{white}{\strut\ttfamily #1}}\hspace{0.6pt}\allowbreak}
\newcommand{\tkd}[1]{\tk{\dg{#1}}}
\newcommand{\tkf}[1]{{\setlength{\fboxsep}{1.1pt}\setlength{\fboxrule}{0.4pt}\fcolorbox{gray!55}{fencebg}{\strut\ttfamily #1}}\hspace{0.6pt}\allowbreak}
\newcommand{\tsp}{\textnormal{\textvisiblespace}}\newcommand{\tnl}{$\hookleftarrow$}\newcommand{\tabk}{$\rightarrowtail$}
\newcommand{\btk}{\textasciigrave\textasciigrave\textasciigrave}

\newcommand{\logoG}{\raisebox{-0.2ex}{\includegraphics[height=1.75ex]{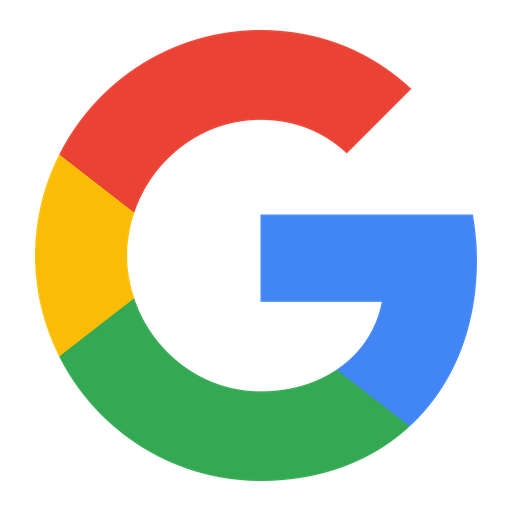}}\hspace{0.25em}}
\newcommand{\logoQ}{\raisebox{-0.2ex}{\includegraphics[height=1.75ex]{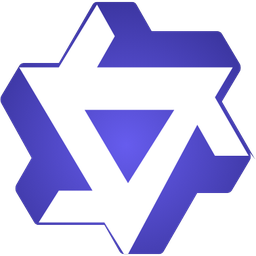}}\hspace{0.25em}}
\newcommand{\logoM}{\raisebox{-0.2ex}{\includegraphics[height=1.75ex]{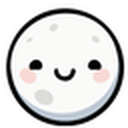}}\hspace{0.25em}}
\space%

\definecolor{linkblue}{rgb}{0.21,0.49,0.74}
\usepackage[pagebackref,breaklinks,colorlinks,allcolors=linkblue]{hyperref}
\hypersetup{pdftitle={Low-Cost Post-Training for Faster Pointing in Generalist VLMs},pdfauthor={Nikolaj Hindsbo, Tony Lei, Sina Ehsani, Bhanu Pallakonda, Dakshi Goel, Prag Mishra}}%
\usepackage{xurl} %

\title{Low-Cost Post-Training for Faster Pointing in Generalist VLMs}

\newif\ifnamed \namedtrue
\ifnamed
\newcommand{\authbox}[1]{\makebox[1.75in][c]{#1}}\newcommand{\eqstar}{\rlap{$^{*}$}}
\author{\authbox{Nikolaj Hindsbo\eqstar}\authbox{Tony Lei\eqstar}\authbox{Sina Ehsani}\\[0.25em]
\authbox{Bhanu Pallakonda}\authbox{Dakshi Goel}\authbox{Prag Mishra}\\[0.6em]
\authbox{\raisebox{-0.12em}{\includegraphics[height=0.95em]{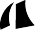}}\hspace{0.3em}Armada}\authbox{Seattle, Washington}\authbox{\small $^{*}$Equal contribution}}
\fi

\begin{document}
\maketitle
\begin{abstract}
\begin{newtext}{}
Open-weight vision-language models now point well without extra training, but they write each location as digits inside JSON. A single point costs 21 to 28 output tokens, and an agent that clicks or counts pays it on every call. Specialist models write a point in a few tokens, but need millions of training examples and can lose much of their base model's general ability. We show that a current generalist can learn a compact output cheaply and keep its other skills. We standardize the input and output across models, with one prompt and two dedicated coordinate tokens per point, taught by a low-rank adapter on 50{,}000 public examples in under two days on one GPU. On four Gemma~4 and Qwen3.5 models (2B--9B), a one-point request takes 24--60\% less time than with the released models and each further point 91--93\% less, matching Moondream~3.1 per point (4.8 against 5.0\,ms). PointArena accuracy rises by 4.5 to 18.4 points, and the models learn to say when an object is absent. Self-replay on the released model's own answers restores most of the general skills that pointing-only training removes. One open model can then point quickly, answer questions and call tools.
\end{newtext}
\par\smallskip\noindent\textup{Code: \href{https://github.com/HindsboNikolaj/two-token-pointing}{\footnotesize\texttt{github.com/HindsboNikolaj/two-token-pointing}}}
\end{abstract}
\space%
\section{Introduction}
\label{sec:intro}

\ifpointing%
\begin{figure}[!]
\centering
\includegraphics[width=\columnwidth]{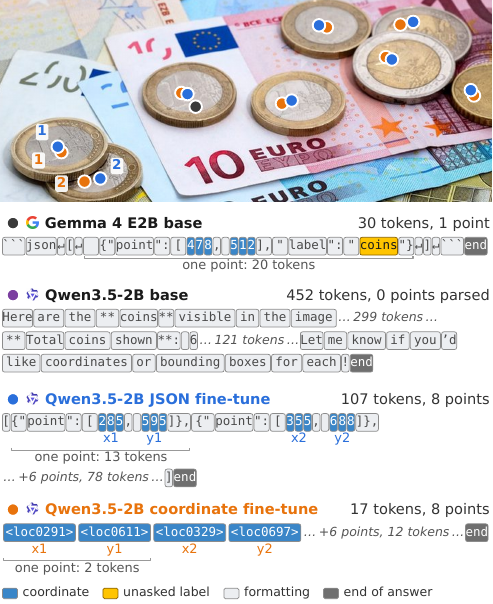}
\caption{Four answers to \texttt{point:\ coins}, the prompt format our fine-tunes are trained and evaluated with, on a PointArena~\cite{cheng2025pointarena} photograph with eight coins. The answers come from the Gemma~4 E2B and Qwen3.5-2B released models and from our two Qwen3.5-2B fine-tunes, one writing JSON and one writing coordinate tokens (explained in Section~\ref{sec:method}). Dots on the photograph show the points parsed from each answer. Each strip shows the answer's output tokens, and x1, y1, x2 and y2 mark the coordinates of points 1 and 2. All four models receive the same prompt so that only the output format differs; with their released prompts (Section~\ref{sec:setup}), both released models point correctly at a coin on this photograph.}
\label{fig:coins}
\end{figure}
\fi

\begin{table*}[t]
\centering\footnotesize\setlength{\tabcolsep}{4pt}\renewcommand{\arraystretch}{0.9}
\begin{tabular*}{\textwidth}{@{\extracolsep{\fill}}lllrlr@{}}
\toprule
Model & Starts from & Weights trained & Training data & GPUs & GPU-hours \\
\midrule
Kosmos-2~\cite{peng2024kosmos2} & Kosmos-1 & all & 91M images & 256 V100 & 6,000 \\
Florence-2~\cite{xiao2024florence2} & DaViT, BART & all & 126M images & -- & -- \\
Rex-Omni~\cite{jiang2026rexomni} & Qwen2.5-VL-3B & all & 22M images & 64 A100 & 12,000 \\
LocateAnything-3B~\cite{wang2026locateanything} & MoonViT, Qwen2.5-3B & all & 138M queries & 256 & -- \\
Molmo-7B-D~\cite{deitke2025molmo} & CLIP, Qwen2-7B & all & 3.2M images & 128 H100 & 2,000 \\
Molmo2-4B~\cite{clark2026molmo2} & SigLIP2, Qwen3-4B & all & 9.3M examples & 128 H100 & 11,000 \\
MolmoPoint-8B~\cite{clark2026molmopoint} & SigLIP2, Qwen3-8B & all & $>$9.3M examples & 80 B200 & 10,000 \\
Moondream~3.1~\cite{moondream31card} & \logoM Moondream~2 & -- & -- & -- & -- \\
\midrule
Ours & \logoG\logoQ Gemma~4, Qwen3.5 & LoRA ($\leq$1.6\%) & 50k examples & 1 H100 & 8--13 \\
\bottomrule
\end{tabular*}\par\vspace{2pt}
\parbox{\textwidth}{\raggedright\scriptsize
--: not reported. GPUs: the largest number used in one training stage. GPU-hours: the sum over all training stages that the authors report, rounded to the nearest thousand. Ours is for one epoch.}\par\vspace{6pt}
\caption{Training cost of earlier pointing and grounding models and of ours. Where the cost is reported, earlier work trains all weights on millions of examples for thousands of GPU-hours. We train a LoRA adapter on 50k examples in 8 to 13 hours per epoch on one H100, for one to three epochs.}
\label{tab:cost}
\end{table*}
\begin{newtext}{}

Computer-use agents and robots act through a model's structured
output~\cite{schick2023toolformer,geng2025jsonschemabench,dong2024xgrammar},
and for both, acting often means pointing at something in an image.
Open-weight vision-language models (VLMs) now point well without extra
training: with the same prompt in our evaluation, PointArena~\cite{cheng2025pointarena}
accuracy rose from 15.6\% for Gemma~3 12B~\cite{gemma2025gemma3} to
70.5\% for Gemma~4 12B~\cite{gemma2026gemma4} (Table~\ref{tab:s-gen}). What has not changed is how
they write a location. Gemma~4 and Qwen3.5 spell out each coordinate in
digit tokens inside JSON, so a single point costs 21 to 28 output
tokens, of which at most six are coordinate digits. An agent pays this
cost on every call, and many calls are the same \mbox{narrow} task. In
computer use, more than half of all actions are clicks, and each click
needs a point~\cite{zhou2026hiconagent}. Across the four models we
study, a one-point request takes 0.16 to 0.38\,s on one H100. A request
that marks 16 objects, as in counting, takes 1.1 to 2.9\,s, and about 90\% of that time is spent writing output tokens (Table~\ref{tab:speed}).\label{sec:motivation}

\looseness=-1 A compact format for locations is well established. Earlier models
write a coordinate as one dedicated
token~\cite{chen2022pix2seq,peng2024kosmos2,xiao2024florence2,beyer2024paligemma}.
Recent specialists such as Rex-Omni and LocateAnything build such tokens on released Large Language Models (LLMs)~\cite{jiang2026rexomni,wang2026locateanything}, and
Moondream reads coordinates from a dedicated
head~\cite{moondream2code,moondream31card}. This work is expensive to repeat, with
millions of training examples and, in most cases, full fine-tuning
across tens to hundreds of GPUs (Table~\ref{tab:cost}). It also has a
cost that is easy to overlook, because training on one skill erodes the
others. Rex-Omni, for example, falls from 68.6 to 34.9 on average over
six general skills against the model it was trained from, and no longer
calls tools (Table~\ref{tab:capability}). It remains open whether a
current generalist can learn a specialist's pointing output from a
small adapter and tens of thousands of examples, while keeping its
accuracy and its other skills.

\looseness=-1 We show that it can, for four current generalists: Gemma~4 E2B and E4B,
and Qwen3.5-2B and 9B. Both families already locate objects on a
0--1000 grid~\cite{gemma4_image_docs,qwen35swift}, so the models do not
have to learn pointing from scratch, only a shorter way to write it.
For each model we train a low-rank adapter (LoRA)~\cite{hu2022lora} on
about 50{,}000 public pointing examples, all converted to one prompt,
\texttt{point: <target>}, and one answer form. The answer uses \nCoord{}
coordinate tokens, one per grid value, so a point is two tokens
(Figure~\ref{fig:coins}). We train these tokens with a sinusoidal
initialization and a Gaussian target, and decode with a stop rule that
keeps answers from ending early (Section~\ref{sec:method}). For
comparison, a second adapter trained on the same data writes the points
as JSON. A further epoch of self-replay, on the released model's own
answers to non-pointing prompts, restores the skills that pointing-only
training removes (Section~\ref{sec:retention}).
\newpage%
\noindent\begin{minipage}{\columnwidth}
\textbf{Our contributions:}
\begin{itemize}[leftmargin=*,topsep=2pt,itemsep=1pt,parsep=0pt]
\item \textbf{A standard pointing interface at low cost.} We convert four kinds of public pointing data, mostly PixMo-Points, into \nTrain{} examples with one prompt and one answer form (Table~\ref{tab:data}). Each coordinate-token adapter trains on them for three epochs on one H100, in under two days, and updates at most 1.6\% of the weights.
\item \textbf{Faster answers.} A point takes two output tokens instead of 21 to 28. Each added point takes 91--93\% less time than with the released models, and a one-point request 24--60\% less (Table~\ref{tab:speed}). Qwen3.5-2B adds a point in 4.8\,ms, against 5.0\,ms for Moondream~3.1 on the same GPU.
\item \textbf{Better pointing, on par with text output.} On PointArena the coordinate-token fine-tunes gain 4.5 to 18.4 points over the released models and score within 2.3 points of the JSON fine-tunes (Table~\ref{tab:pr}). They answer ``nothing there'' on 90--97\% of photographs without the target.
\item \textbf{The model stays a generalist.} Pointing-only training removes almost all of Qwen3.5-2B's general skills. Self-replay restores them to 66.5 on average over six tasks, against 69.2 for the released model, with no loss in pointing accuracy (measured on the one-epoch adapter; Table~\ref{tab:capability}).
\end{itemize}
\end{minipage}
\vspace{2pt}

In practice, a pipeline can then use one model to point, answer
questions and call tools. We expect newly released generalists that
already locate objects to reach the same interface at a similar cost.
Boxes and other outputs that a program reads are natural next targets.
We release the pipeline; the training data will follow.
\end{newtext}
\space%
\space%

\section{Related work}
\label{sec:related}
\ifdefined\standalonesupp\ifdefined\busfigshown\else\gdef\busfigshown{}%
\begin{figure*}[t]
  \centering
  \includegraphics[width=\linewidth]{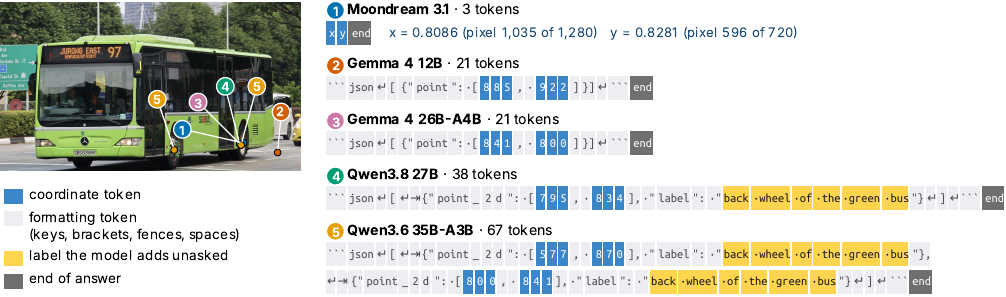}
  \caption{ Answers to ``Point to the back wheel of the green bus.'' (PointArena photograph), one per model in its own format. Each cell is one output token; blue is coordinates, grey formatting, yellow a label the model writes from its training although the prompt does not ask for one, which adds tokens and so time per point (Qwen3.5-2B and 9B add one to 95.4\% and 89.3\% of List answers).}
  \label{fig:tokens}
\end{figure*}
\fi\else\fi
\begin{newtext}{}
\subsection{Pointing as a model skill}
Molmo and its PixMo data made pointing a trained skill of an
open-weight VLM. The model writes each point as text and counts by
pointing~\cite{deitke2025molmo}. MolmoPoint~\cite{clark2026molmopoint}
and \mbox{Moondream} followed with dedicated pointing mechanisms, and
Moondream exposes point and detect as skills with a structured
output~\cite{moondream_docs,moondream31card}. A fixed output structure
lets a program act on the answer without parsing free text.

That matters because VLMs increasingly run inside tool-calling
workflows that parse a structured answer and act on it. Graphical user interface (GUI) agents locate screen elements from screenshots alone~\cite{cheng2024seeclick},
and RoboPoint predicts image points from language as affordances for
robot navigation and manipulation~\cite{yuan2024robopoint}. SCOPE uses
Moondream and Qwen VLMs to point and detect, and steers a
pan-tilt-zoom camera from natural-language
requests~\cite{hindsbo2026scopehri}. Decision models such as
Jev~\cite{almeida2026jev} and Clef~\cite{cloudflare2026clef} rest on
the same premise as our coordinate tokens. They answer a typed question
in a single forward pass instead of writing free text that code must
parse.

\subsection{Optimized input tokens}
Several works lower the cost of what a model reads by packing
structure into a few tokens. LayTextLLM represents each text box of a
document by a single embedding placed next to that box's text. The
input gets shorter, and performance improves over earlier LLMs that read optical character recognition (OCR) output~\cite{lu2025laytextllm}. Memorilla condenses a whole document
collection into 16 memory tokens for a frozen text LLM and reaches the
best average performance among its memory
baselines~\cite{fallahpour2026memorilla}. Gist tokens compress a prompt
by up to 26 times ``with minimal loss in output
quality''~\cite{mu2023gist}. We apply the same idea to what a model
writes.

\subsection{Optimized output token formats}
The first step was to give each coordinate value its own vocabulary
token (e.g.\ \texttt{\textless loc512\textgreater}), so that a
coordinate costs one token instead of several digits. Early models were
built around such tokens. Pix2Seq trained a detector to write them from
scratch~\cite{chen2022pix2seq}, and Kosmos-2 and Florence-2 pretrained
their location tokens on about a hundred million images
each~\cite{peng2024kosmos2,xiao2024florence2}. Kosmos-2.5 uses location
tokens to place text lines in documents~\cite{lv2023kosmos25}, and
PaliGemma adds 1{,}024 of them to the Gemma vocabulary for detection
and referring expressions~\cite{beyer2024paligemma}.

Later work added coordinate tokens to VLMs that were already released.
Rex-Omni repurposes the last vocabulary rows of Qwen2.5-VL-3B as
coordinates, so a box takes four tokens where text needs
15~\cite{jiang2026rexomni}. GETok adds grid tokens to Qwen2.5-VL-7B,
and one token then names a cell of the image~\cite{ren2025getok}. New
tokens alone do not guarantee a gain. Phi-Ground found that its added
coordinate tokens trained worse than plain digits under every
initialization it tried~\cite{zhang2025phiground}.

A third group ties the output to the image itself or changes how
coordinates are decoded. MolmoPoint points in three steps, to an image patch, a subpatch inside it and a location inside that, which cuts a point from eight tokens to three~\cite{clark2026molmopoint}. GUI-Actor aligns
one action token with the image patches through an attention
head~\cite{wu2025guiactor}. Moondream reads each coordinate from a
dedicated coordinate head~\cite{moondream2code}. LocateAnything uses
multi-token prediction to write all coordinates of a box or point in a
single forward pass~\cite{wang2026locateanything}. 

Table~\ref{tab:cost} lists what these systems spent on training. Most
start from a previous-generation model, update all of its parameters,
and train on millions of examples, such as 22M images for Rex-Omni and
138M queries for
LocateAnything~\cite{jiang2026rexomni,wang2026locateanything}. We start
from current models and train a LoRA adapter on about 50{,}000 examples, in under two days on one H100. Table~\ref{tab:capability}
adds what the training took away, with each released specialist set
beside the model it was trained from. Prompting and constrained
decoding do not remove the token cost. They change the form of an
answer, while the tokenizer still sets how many tokens it takes
(Appendix~\ref{sec:s-prompts}, Table~\ref{tab:s-forms}).
\end{newtext}

\space%
\space%
\space%
\ifpointing%
\fi%
\ifpointing%
\fi%
\begin{newtext}{}
\section{Method}
\label{sec:method}

\subsection{Standardized dataset}\label{sec:data}

Table~\ref{tab:data} lists our training data. Every fine-tune trains on the
pointing set, and the self-replay set is used only in
Section~\ref{sec:retention}. The pointing set combines four kinds of public
data, so that the model sees answers with one point, many points, and no
point. PixMo-Points~\cite{deitke2025molmo} is the largest part, because it was
created to teach pointing.

The sources store their ground truth in different forms, such as pixel
coordinates and masks. We convert every pointing example to one prompt and one
answer. The prompt is the image followed by the text \promptForm{}. The answer
gives each point as two whole numbers from 0 to \coordMax{}, \axisOrder{}. We
choose this grid because both model families already write locations on it, so
the adapter teaches a new way to write a location and not a new coordinate
system.
\subsection{Answer formats}\label{sec:coordtok}
For each model, we train two fine-tunes on the same answers, so that they
differ only in how the numbers are written. The JSON format writes the numbers
as text, with an empty list for an absent target. The coordinate-token format
gives each grid value its own token, so a point is two tokens. For example,
Qwen3.5 writes the point $(291, 611)$ as \texttt{<loc0291><loc0611>}. An
answer is its points followed by the model's end token, and an absent target
gives the end token alone. Figure~\ref{fig:coins} shows both formats answering
the same prompt.

The two families get the \nCoord{} coordinate tokens, about 0.4\% of each
vocabulary, in different ways. Gemma~4 has reserved tokens that it does not
use, and we assign the coordinates to them. For Qwen3.5, we add new tokens and
extend the embedding matrix. In both families, we \mbox{initialize} the
coordinate-token embeddings with a sinusoid and train them together with the
adapter.

\subsection{Fine-tuning and loss}
We train each model with a LoRA adapter~\cite{hu2022lora} on the
attention and feed-forward projections of every decoder layer. Both formats
are trained with cross-entropy, and they differ in the target. The JSON format
uses the standard target, which puts all weight on the correct token. For a
coordinate token, this target treats a prediction one grid step off the same
as one far off. The coordinate-token format therefore spreads the target over
the neighboring coordinate tokens. Equation~\eqref{eq:gauss} defines this
target as a Gaussian centered on the true coordinate,
\begin{equation}
q_k = \frac{\exp\!\big(-(k-c)^2 / 2\sigma^2\big)}{\sum_{j=0}^{\coordMax} \exp\!\big(-(j-c)^2 / 2\sigma^2\big)},
\label{eq:gauss}
\end{equation}
where $q_k$ is the target probability of coordinate token $k$, $c$ is the true
coordinate, and $\sigma = 2$ grid steps is the standard deviation.
Equation~\eqref{eq:loss} gives the loss for one coordinate,
\begin{equation}
\mathcal{L} = -\sum_{k=0}^{\coordMax} q_k \log P(\textit{coord}_k),
\label{eq:loss}
\end{equation}
where $P(\textit{coord}_k)$ is the probability that the model assigns to
coordinate token $k$. The end token keeps the standard target.
\subsection{Decoding scheme}\label{sec:decodescheme}
At inference time, we change greedy decoding in two ways. First, we smooth the
probabilities of the coordinate tokens with a Gaussian of the same $\sigma$ as
in Equation~\eqref{eq:gauss}, and the model writes the token with the highest
smoothed probability. Second, we change when the answer stops. With greedy
decoding, the end token only has to beat the single most probable coordinate
token. With our stop rule, the answer ends after a point only if the end token
holds more than a share $\tau$ of the probability against all coordinate
tokens,
\begin{equation}
\frac{P(\textit{end})}{P(\textit{end}) + \sum_{k=0}^{\coordMax} P(\textit{coord}_k)} > \tau .
\label{eq:tau}
\end{equation}
We use $\tau = 0.4$, selected using accuracy on the PointArena
evaluation items. PointArena therefore serves both for threshold
selection and evaluation.
Table~\ref{tab:s-tau} reports precision and recall for other thresholds.
Before the first point, the model decides whether there is anything to point
at, and this decision stays greedy.
\end{newtext}
\space%

\begin{table}[t]
\centering\scriptsize\setlength{\tabcolsep}{3pt}
\begin{tabular*}{\columnwidth}{@{\extracolsep{\fill}}>{\raggedright\arraybackslash}p{0.42\columnwidth}>{\raggedright\arraybackslash}p{0.34\columnwidth}r@{}}
\toprule
\multicolumn{3}{@{}l}{\textbf{Pointing set}} \\
Source & Answer & \multicolumn{1}{r@{}}{Examples} \\
\midrule
PixMo-Points train~\cite{deitke2025molmo} & every instance of the label & 32,032 \\
RefCOCO, RefCOCO+~\cite{yu2016refcoco}, RefCOCOg~\cite{mao2016refcocog} & one point inside the object mask & 9,000 \\ %
CoCount~\cite{huang2026countex}, FSC-147~\cite{ranjan2021fsc147} & every instance (counting) & 3,965 \\ %
COCO 2017~\cite{lin2014coco}, absent class & no point & 4,993 \\ %
\midrule
Total & & 49,990 \\
\bottomrule
\end{tabular*}\par\vspace{4pt}
\begin{tabular*}{\columnwidth}{@{\extracolsep{\fill}}>{\raggedright\arraybackslash}p{0.42\columnwidth}>{\raggedright\arraybackslash}p{0.34\columnwidth}r@{}}
\toprule
\multicolumn{3}{@{}l}{\textbf{Self-replay}} \\
Source & Prompt & \multicolumn{1}{r@{}}{Examples} \\
\midrule
Pointing-set photos$^{a}$ & where, what is near, how many (in words) & 5,000 \\
VCR~\cite{zellers2019vcr}, PlotQA~\cite{methani2020plotqa}, AI2D~\cite{kembhavi2016ai2d} & image questions & 2,500 \\
VQAv2~\cite{goyal2017vqav2} (COCO train2014) & image questions & 1,235 \\
COCO train2014~\cite{lin2014coco} & captions & 1,235 \\
TextOCR train~\cite{singh2021textocr} & reading text & 1,235 \\
Open Images v7 train~\cite{kuznetsova2020openimages} & boxes & 2,000 \\
GSM8K train~\cite{cobbe2021gsm8k} & math (text only) & 2,000 \\
OpenAssistant Guanaco~\cite{kopf2023openassistant,dettmers2023qlora} & chat (text only) & 1,000 \\
glaive-function-calling-v2~\cite{glaive2023functioncalling} & tool calls (text only) & 1,000 \\
\midrule
Total & & 17,205 \\
\bottomrule
\end{tabular*}\par\vspace{2pt}
\parbox{\columnwidth}{\raggedright $^{a}$Template questions about the pointing target of each photograph.}
\caption{Training data, with the number of examples we take from each source.
Pointing set: the examples that every fine-tune trains on
(Section~\ref{sec:data}). Self-replay: the non-pointing prompts, whose targets
are the released model's own answers (Section~\ref{sec:retention}).}
\label{tab:data}
\end{table}

\ifpointing\fi%
\ifpointing\else\fi%
\begin{newtext}{}
\section{Experimental setup}
\label{sec:setup}

\subsection{Models}
We fine-tune \runModels{}, starting from the released instruction-tuned
\mbox{checkpoints}~\cite{gemma4card,gemma2026gemma4,qwen35card}, which we call the released models. Each released model gives two
fine-tunes, one per answer format of Section~\ref{sec:coordtok}, and both
use the prompt of Section~\ref{sec:data}.

The Gemma~4 model card lists pointing as a capability~\cite{gemma4card}, but neither family publishes a pointing prompt or endpoint, so we query each released model with the closest published prompt, described in Table~\ref{tab:s-prompts}.

As references, we evaluate three released pointing specialists,
Rex-Omni~\cite{jiang2026rexomni},
LocateAnything-3B~\cite{wang2026locateanything} and
Moondream~3.1~\cite{moondream31card}, each through its own pointing
interface. We run Rex-Omni and LocateAnything-3B with Hugging Face
Transformers and the point and box prompts of their own code and model
card, and Moondream~3.1 with its own engine, Photon, and its point and
detect skills, which take no prompt text. All three decode greedily and
receive each photograph at its published size.

Gemma~4 encodes each image with its largest image-token budget,
1{,}120 tokens. Qwen3.5 uses its released image processor, which keeps
the aspect ratio and sets the number of image tokens by the image size.
Training and evaluation use the same image settings for both families.

\subsection{Benchmarks}
Our main benchmark is PointArena~\cite{cheng2025pointarena}, scored with its official rule on its 782 non-steerable items, whose prompts give no pixel coordinates. We
also report the PixMo-Points point score on 365 items of its evaluation set~\cite{deitke2025molmo}, and COCO absent, the share of 500
COCO photographs~\cite{lin2014coco} with a missing class that the model answers with no point. We combine PointArena and COCO absent into an F1 score for pointing (Table~\ref{tab:pr}): recall is PointArena accuracy, and precision is the share of right answers among all answers that give a point, on PointArena and COCO absent together. Section~\ref{sec:retention}
describes the general-skill benchmarks.

\subsection{Implementation details}\label{sec:impl}
One epoch on the pointing set takes \trainHours{} hours on one H100 GPU; Table~\ref{tab:pr} also shows the coordinate-token fine-tunes after three epochs. The trained weights are \trainPct{} of
each model's parameters, and Table~\ref{tab:s-settings} gives the full recipe.
Every prompt uses the model's own chat template, with no system message and
with thinking off. Coordinate-token fine-tunes use the decoding scheme of
Section~\ref{sec:decodescheme}, while JSON fine-tunes and released models decode greedily.
Main runs use one seed. Two more seeds per fine-tune land within 2.4 points of
the main run on PointArena with our decoding scheme. 
\end{newtext}
\space%

\subsection{Speed measurement}
\label{sec:speed}

We time each model on one H100 GPU, one request at a time, with greedy
decoding, also for the coordinate-token fine-tunes. Every model answers the same 40 photographs at
$1024\times768$ pixels, three times each after four warm-up requests.
At this size, Gemma~4, Qwen3.5 and Moondream~3.1 receive 1{,}066, 770
and 729 image tokens, so their prefill inputs are within a factor of
1.5 of each other. An answer with $N$ points takes about $aN+b$ output
tokens, so we fit request time against $N$
and report the time of a one-point answer and the time per added point.
The time per added point comes almost entirely from decoding, so the
difference in image tokens mainly affects the one-point time. Gemma~4
and Qwen3.5 run on vLLM~0.30.0 \cite{kwon2023vllm}; Moondream~3.1 runs on its own engine,
Photon (Kestrel~0.7.0) \cite{moondream_photon}, with a BF16 key-value cache like our models. We time each request from the moment it is sent until the last answer token arrives. Both engines have metadata that reports how long prefill and decode take. Prefill runs the model once over the image and the prompt, including the image encoder, and decode writes the answer tokens. The rest of the time is preprocessing, which happens on the CPU before the model runs and covers request handling, image resizing and tokenization. Table~\ref{tab:speed} splits the one-point time into these three parts.

\space%
\section{Results}
\label{sec:results}

\paragraph{Fine-tuning correctly teaches the answer format.} All coordinate-token fine-tunes output answers that consist of only coordinate tokens and the end token,
while the JSON fine-tunes match the trained JSON form in at least 97.8\% (Gemma~4 E2B: 98.2\%) of answers. However, learning the formats causes the pointing-only fine-tunes to lose accuracy on other benchmarks (Table~\ref{tab:capability}). To recover it, we try self-replay,
which we evaluate in Section~\ref{sec:retention}.

\paragraph{The coordinate format reduces latency.}
The coordinate-token format cuts latency against both the JSON fine-tunes and the released models (Table~\ref{tab:speed}). Each added point takes 84\% to 85\% less time than with the JSON fine-tunes and 91\% to 93\% less than with the released models. A one-point request takes 24\% to 60\% less time than with the released models. Furthermore, a whole 16-point request takes 68\% to 78\% less time than with the JSON fine-tunes.

\begin{table}[t]
\centering\scriptsize\setlength{\tabcolsep}{3pt}
\ifdefined\prtable\else\newsavebox{\prtable}\fi
\sbox{\prtable}{\begin{tabular}{@{}llrrrr@{}}
\toprule
Model & Answer & PointArena & \begin{tabular}[b]{@{}r@{}}PixMo-\\Points\end{tabular} & \begin{tabular}[b] {@{}r@{}}COCO\\absent\end{tabular} & F1 \\
\midrule
\logoG Gemma~4 E2B & Released & 45.9 & 30.2 & 4.4 & 35.2 \\
 & JSON, 1 ep. & 62.0 & \textbf{55.8} & 90.2 & 60.2 \\
 & Coord., 1 ep. & 54.7 & 44.5 & \textbf{96.2} & 56.4 \\
 & Coord., 3 ep. & \textbf{64.3} & 55.1 & 93.4 & \textbf{63.2} \\
\addlinespace[2pt]
\logoG Gemma~4 E4B & Released & 59.2 & 42.8 & 51.0 & 51.4 \\
 & JSON, 1 ep. & \textbf{71.9} & 59.6 & 87.6 & \textbf{69.3} \\
 & Coord., 1 ep. & 61.3 & 47.5 & \textbf{94.0} & 60.4 \\
 & Coord., 3 ep. & 71.2 & \textbf{62.2} & 90.4 & 69.2 \\
\addlinespace[2pt]
\logoQ Qwen3.5-2B & Released & 57.2 & 42.6 & 88.2 & 57.0 \\
 & JSON, 1 ep. & \textbf{71.0} & \textbf{55.0} & 91.6 & 69.2 \\
 & Coord., 1 ep. & 68.0 & 52.3 & \textbf{97.6} & 67.7 \\
 & Coord., 3 ep. & 70.1 & 53.0 & 97.2 & \textbf{69.5} \\
\addlinespace[2pt]
\logoQ Qwen3.5-9B & Released & 74.4 & 58.5 & 59.6 & 66.0 \\
 & JSON, 1 ep. & \textbf{80.2} & \textbf{69.7} & 86.2 & 76.8 \\
 & Coord., 1 ep. & 78.4 & 67.0 & \textbf{92.4} & 76.6 \\
 & Coord., 3 ep. & 78.9 & 66.5 & 92.2 & \textbf{77.0} \\
\bottomrule
\end{tabular}}%
\ifdim\wd\prtable>\columnwidth\resizebox{\columnwidth}{!}{\usebox{\prtable}}\else\makebox[\columnwidth]{\usebox{\prtable}}\fi
\caption{Pointing accuracy of the released models and our fine-tunes. PointArena and PixMo-Points are pointing accuracy, and COCO absent is the share of photographs without the target where the model says nothing is there (Section~\ref{sec:setup}). F1 combines PointArena accuracy, as recall, with precision, the share of right answers among all answers that give a point on PointArena and COCO absent together. JSON and Coord.\ are our fine-tunes after one or three epochs, and Coord.\ uses our decoding scheme (Section~\ref{sec:method}). Bold marks the best value for each model.}
\label{tab:pr}
\end{table}

\ifpointing
\begin{table}[t]
\centering\scriptsize\setlength{\tabcolsep}{2.5pt}
\ifdefined\speedtable\else\newsavebox{\speedtable}\fi
\sbox{\speedtable}{\begin{tabular}{@{}llrrrrrrrr@{}}
\toprule
& & \multicolumn{2}{c}{Tokens} & \multicolumn{2}{c}{Time (ms)} & \multicolumn{4}{c}{1-point request (ms)} \\
\cmidrule(lr){3-4}\cmidrule(lr){5-6}\cmidrule(l){7-10}
Model & Answer & $a$ & $b$ & Per token & Per point & Pre. & Prefill & Decode & Total \\
\midrule
\multicolumn{10}{@{}l}{\emph{About 2B active parameters}} \\
\logoG Gemma~4 E2B & Base   & 21.2 &  7.1 & 4.34 &  94.2 & 82 & 127 & 105 & 313 \\
                   & JSON   & 12.9 &  2.0 & 4.31 &  58.0 & 79 & 128 &  57 & 264 \\
                   & Coord. &  2.0 &  1.0 & 4.15 &   8.8 & 83 & 127 &   8 & 218 \\
\addlinespace[2pt]
\logoQ Qwen3.5-2B  & Base   & 27.7 & 11.0 & 2.30 &  64.5 & 62 &  46 &  48 & 156 \\
                   & JSON   & 13.0 &  3.0 & 2.32 &  30.1 & 62 &  47 &  36 & 145 \\
                   & Coord. &  2.0 &  1.0 & 2.45 &   4.8 & 61 &  52 &   5 & 118 \\
\addlinespace[2pt]
\logoM Moondream~3.1 & Coord. & 2.0 & 1.0 & 2.47 &   5.0 & 21 &  37 &   5 &  63 \\
\midrule
\multicolumn{10}{@{}l}{\emph{Larger references}} \\
\logoG Gemma~4 E4B & Base   & 22.6 &  9.3 & 6.58 & 149.8 & 80 & 131 & 165 & 375 \\
                   & JSON   & 13.0 &  2.0 & 6.56 &  86.5 & 83 & 132 &  91 & 305 \\
                   & Coord. &  2.0 &  1.0 & 6.34 &  13.2 & 80 & 134 &  13 & 226 \\
\addlinespace[2pt]
\logoQ Qwen3.5-9B  & Base   & 24.9 & 11.0 & 6.89 & 171.6 & 65 &  64 & 221 & 351 \\
                   & JSON   & 12.9 &  3.0 & 6.88 &  89.0 & 65 &  63 & 103 & 231 \\
                   & Coord. &  2.0 &  1.0 & 6.83 &  14.0 & 63 &  63 &  13 & 139 \\
\bottomrule
\end{tabular}}%
\ifdim\wd\speedtable>\columnwidth\resizebox{\columnwidth}{!}{\usebox{\speedtable}}\else\makebox[\columnwidth]{\usebox{\speedtable}}\fi
\caption{Output tokens and request time on one H100. Every model answers the same 40 photographs at $1024\times768$ pixels, one request at a time, with Gemma~4 and Qwen3.5 on vLLM and Moondream~3.1 on its own engine. Section~\ref{sec:speed} gives the full setup. Base rows are the released models with their released prompts, and the JSON and Coord.\ rows are our fine-tunes. An answer with $N$ points takes $aN+b$ output tokens, and $b$ counts the end token. The per-token time is the median time to decode one output token, and the per-point time is what each extra point adds. The 1-point request runs from sending a request to receiving a one-point answer, split into preprocessing, prefill and decode. The per-point and 1-point times both come from a line fitted to request time against $N$.}
\label{tab:speed}
\end{table}
\fi

The gain comes from how many tokens an answer takes. Both tokenizers write every digit as one token, so the cost of a point is
set by how the answer is written, not by the model (Figure~\ref{fig:coins} and Table~\ref{tab:s-forms}). A point costs 21.2 to 27.7 tokens in the released models' answers and 12.9 to 13.0 in our JSON fine-tunes (Table~\ref{tab:speed}), of which at most six are
coordinates, against two with our
coordinate tokens. The two families differ only in what they write: Qwen's key \texttt{point\_2d} takes four tokens against one
for Gemma's \texttt{point}, and Qwen repeats the label in every point. Prompting does not remove this cost, because trained
formats seep into the answers: Qwen3.5-2B and 9B keep the label in 95.4\% and 89.3\% of answers to a prompt that asks for a bare
list. Boxes follow the same pattern, at 38 to 40 JSON tokens per box against four coordinate tokens.

\paragraph{Greedy decoding stops too early.}
With plain greedy decoding, an answer ends as soon as the end token is more probable than the single most probable coordinate token, even when the coordinate tokens together hold more probability. The coordinate-token fine-tunes therefore often stop before every target is pointed at, and their PointArena \mbox{accuracy} is 7.2 to 20.0 points below the JSON fine-tunes (Table~\ref{tab:s-tau}). Our decoding scheme (Section~\ref{sec:decodescheme}) raises every model above its released model, to within 1.8 to 10.6 points of the JSON fine-tunes after one epoch (Table~\ref{tab:pr}).

\paragraph{Abstaining and decoding shape precision and recall.}
  Training on photographs where the target is absent teaches the models to abstain. After one epoch, the coordinate-token fine-tunes answer with no point on 92.4\% to 97.6\% of the COCO absent photographs, and the JSON fine-tunes on 86.2\% to 91.6\% (Table~\ref{tab:pr}). This is more than chance. When we pair the present object of each photograph with a random absent one, the models give the absent object the higher end-token probability on 96\% to 97\% of the photographs, and on 92\% to 94\% when the absent object is a hard one (Table~\ref{tab:s-samephoto}). Abstaining also sets how much fine-tuning raises precision. Gemma~4 E2B says that nothing is there on only 4.4\% of the COCO absent photographs, and its precision rises by about 30 points with either fine-tune. Qwen3.5-2B already abstains on 88.2\% of them, and its precision rises by about 11 points (Table~\ref{tab:s-prf}).

Decoding changes the balance between PointArena accuracy and precision. With plain greedy decoding, Gemma~4 E2B reaches 46.9 on PointArena with precision 49.7. Applying the stop rule before the first point as well raises PointArena accuracy to 56.0 and precision to 50.3, but reduces the share of COCO absent photographs answered with no point from 96.2\% to 81.0\%. Our full decoder combines Gaussian smoothing with greedy initial abstention and threshold-based stopping after completed points. It reaches 54.7 on PointArena with precision 58.2. Because the full decoder also changes the initial abstention rule relative to this stop-only ablation, the comparison does not isolate the effect of Gaussian smoothing. After three epochs, the coordinate-token fine-tunes reach the highest F1 on three of the four models (Table~\ref{tab:pr}).

\begin{figure}[t]
\centering
\includegraphics[width=\columnwidth]{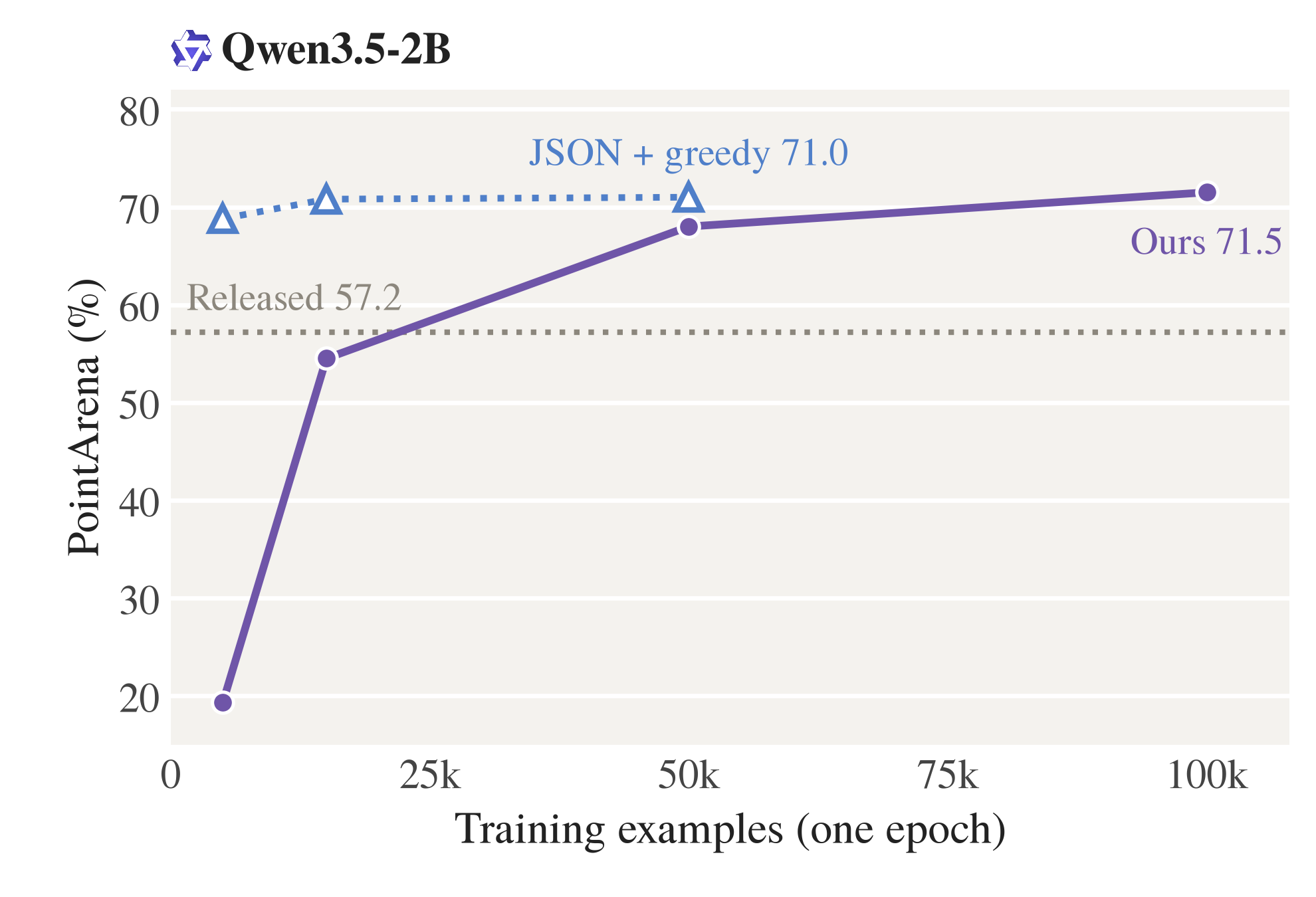}
\caption{PointArena accuracy of Qwen3.5-2B against the number of training examples seen. Solid: the coordinate-token fine-tune with our decoding scheme (Section~\ref{sec:method}), trained for one epoch on 10\%, 30\% or all of the 49{,}990 examples of Table~\ref{tab:data}, or on 100{,}000 examples. Blue dotted: the JSON fine-tune on 10\%, 30\% and all examples, decoded greedily. Grey dotted: the released model with its released prompt. Exact values, the Gemma~4 runs and the 2- and 3-epoch runs are in Table~\ref{tab:s-prf}.}
\label{fig:dataeff}
\end{figure}

\paragraph{Coordinate tokens need more training than JSON.}
Both model families were already trained to write JSON, but the coordinate tokens are new to them. After one epoch, every coordinate-token fine-tune is still below its JSON fine-tune on PointArena (Table~\ref{tab:pr}). The gap is largest for Gemma~4, which suggests that its training has not converged. Two more epochs raise Gemma~4 E2B from 54.7 to 64.3 and E4B from 61.3 to 71.2 ($p<0.001$, exact McNemar test, Holm-corrected), and neither then differs significantly from its JSON fine-tune. After three epochs, the coordinate-token fine-tunes gain 4.5 to 18.4 points over the released models on PointArena and come within 2.3 points of the JSON fine-tunes (Table~\ref{tab:pr}). The Qwen3.5 fine-tunes start closer to JSON and change little with more epochs. For them, more data helps more than more epochs. Qwen3.5-2B reaches 71.5 after one epoch on 100{,}000 examples, against 71.0 for its JSON fine-tune, but only 19.3 with a tenth of the examples (Figure~\ref{fig:dataeff}).

\definecolor{capDnBig}{RGB}{244,177,131}%
\definecolor{capDnSm}{RGB}{252,228,214}%
\definecolor{capUp}{RGB}{210,227,245}%
\definecolor{capFrame}{gray}{0.6}%
\definecolor{capReplay}{gray}{0.93}%
\providecommand{\capLossB}[1]{\cellcolor{capDnBig}#1}
\providecommand{\capLossS}[1]{\cellcolor{capDnSm}#1}
\providecommand{\capGain}[1]{\cellcolor{capUp}#1}
\providecommand{\capfn}[1]{\rlap{$^{#1}$}}%
\providecommand{\capbench}[1]{\textcolor{capGreyText}{\scriptsize #1}}%
\providecommand{\capbenchs}[1]{\textcolor{capGreyText}{\fontsize{6}{7}\selectfont #1}}%
\definecolor{capRefGrey}{gray}{0.88}%
\begin{table*}[t]
\centering\footnotesize\setlength{\tabcolsep}{1pt}\renewcommand{\arraystretch}{1.05}
\ifdefined\capw\else\newlength{\capw}\fi\setlength{\capw}{\dimexpr(\textwidth-1.40in-18\tabcolsep)/9\relax}
\begin{tabular}{@{}p{1.40in}*{9}{>{\centering\arraybackslash}p{\capw}}@{}}
\toprule
 & \multicolumn{2}{c}{Grounding} & \multicolumn{7}{c}{General skills} \\
\cmidrule(lr){2-3}\cmidrule(l){4-10}
Model & Point & Detect & Questions & Reading text & Captions & Math & Instructions & Tool calls & Avg. \\[-2pt]
 & \capbenchs{PointArena} & \capbenchs{RefCOCOg} & \capbenchs{RealWorldQA} & \capbenchs{TextVQA} & \capbenchs{Flickr30k} & \capbenchs{GSM8K} & \capbenchs{IFEval} & \capbenchs{BFCL} & \\[-2pt]
 & \capbenchs{\cite{cheng2025pointarena}} & \capbenchs{\cite{mao2016refcocog}} & \capbenchs{\cite{xai2024realworldqa}} & \capbenchs{\cite{singh2019textvqa}} & \capbenchs{\cite{young2014flickr30k}} & \capbenchs{\cite{cobbe2021gsm8k}} & \capbenchs{\cite{zhou2023ifeval}} & \capbenchs{\cite{patil2025bfcl}} & \\[-1pt]
\midrule
\multicolumn{10}{@{}l}{\emph{Earlier pointing specialists, each under the model it was trained from}} \\
\rowcolor{capRefGrey}\logoQ Qwen2.5-VL-3B & 57.2 & 84.4 & 59.6 & 76.8 & \textbf{66.8} & 82.6 & 47.3 & 78.7 & 68.6 \\
\quad Rex-Omni & \cellcolor[RGB]{128,172,219}\textbf{\underline{73.0}} & \cellcolor[RGB]{254,248,242}82.5 & \cellcolor[RGB]{242,181,128}43.8 & \cellcolor[RGB]{235,141,58}24.3 & \cellcolor[RGB]{254,249,245}\underline{65.6} & \cellcolor[RGB]{239,162,94}47.9 & \cellcolor[RGB]{239,162,95}27.7 & \cellcolor[RGB]{232,125,30}0.0\rlap{$^{*}$} & \cellcolor[RGB]{237,155,82}34.9 \\
\rowcolor{capRefGrey}\logoQ Qwen2.5-3B (text only) & -- & -- & -- & -- & -- & 84.5 & 60.6 & 81.3 & -- \\
\quad LocateAnything-3B & 64.5 & \textbf{\underline{89.8}} & 6.6 & 0.0 & 0.3 & \cellcolor[RGB]{232,125,31}0.8 & \cellcolor[RGB]{235,141,58}19.2 & \cellcolor[RGB]{232,125,30}0.0\rlap{$^{*}$} & 4.5 \\
\rowcolor{capRefGrey}\logoM Moondream~3.1 & 67.4 & 88.3 & 57.6 & 75.6 & 45.9 & 6.5 & 70.1 & 47.7 & 50.6 \\
\midrule
\multicolumn{10}{@{}l}{\emph{Current generalists and our fine-tunes}} \\
\rowcolor{capRefGrey}\logoG Gemma~4 E2B & 45.9 & 21.4 & 51.0 & 70.5 & 41.3 & \textbf{91.2} & \textbf{80.6} & \textbf{87.9} & \textbf{70.4} \\
\quad pointing only & \cellcolor[RGB]{158,191,227}54.7 & \cellcolor[RGB]{232,125,30}0.0 & \cellcolor[RGB]{232,126,31}0.9 & \cellcolor[RGB]{235,141,58}22.6 & \cellcolor[RGB]{254,248,242}40.4 & \cellcolor[RGB]{254,249,245}89.6 & \cellcolor[RGB]{245,198,157}66.4 & \cellcolor[RGB]{233,128,35}6.3\rlap{$^{*}$} & \cellcolor[RGB]{238,157,86}37.7 \\
\quad + self-replay & \cellcolor[RGB]{198,218,239}51.3 & \cellcolor[RGB]{136,177,221}26.8 & \cellcolor[RGB]{252,253,254}51.4 & \cellcolor[RGB]{247,250,253}71.8 & \cellcolor[RGB]{252,238,226}39.2 & \cellcolor[RGB]{255,253,251}\underline{90.6} & \cellcolor[RGB]{254,248,242}\underline{78.7} & \cellcolor[RGB]{255,254,254}\underline{87.7} & \cellcolor[RGB]{255,253,251}\underline{69.9} \\
\addlinespace[2pt]
\rowcolor{capRefGrey}\logoQ Qwen3.5-2B & 57.2 & 85.5 & \textbf{67.7} & 78.4 & 49.1 & 78.8 & 67.1 & 74.0 & 69.2 \\
\quad pointing only & \cellcolor[RGB]{159,192,228}68.0 & \cellcolor[RGB]{232,125,30}0.0 & \cellcolor[RGB]{232,125,31}0.7 & \cellcolor[RGB]{232,125,30}0.0 & \cellcolor[RGB]{232,125,30}0.0 & \cellcolor[RGB]{232,126,31}1.1 & \cellcolor[RGB]{234,134,45}12.4 & \cellcolor[RGB]{232,125,30}0.0\rlap{$^{*}$} & \cellcolor[RGB]{232,126,33}2.4 \\
\quad + self-replay & \cellcolor[RGB]{159,192,228}68.0 & \cellcolor[RGB]{255,255,254}85.4 & \cellcolor[RGB]{254,248,243}\underline{66.3} & \cellcolor[RGB]{251,252,254}\textbf{\underline{79.1}} & \cellcolor[RGB]{243,188,140}38.1 & \cellcolor[RGB]{254,250,246}77.6 & \cellcolor[RGB]{254,249,244}65.8 & \cellcolor[RGB]{254,247,241}72.1 & \cellcolor[RGB]{253,242,233}66.5 \\
\bottomrule
\end{tabular}\\[3pt]
{\centering \setlength{\unitlength}{1pt}\begin{picture}(260.0,12.0)(-10,-8)\put(0.00,0){\color[RGB]{232,126,31}\rule{1.05pt}{4.0pt}}\put(1.00,0){\color[RGB]{232,127,33}\rule{1.05pt}{4.0pt}}\put(2.00,0){\color[RGB]{232,128,35}\rule{1.05pt}{4.0pt}}\put(3.00,0){\color[RGB]{233,129,37}\rule{1.05pt}{4.0pt}}\put(4.00,0){\color[RGB]{233,130,38}\rule{1.05pt}{4.0pt}}\put(5.00,0){\color[RGB]{233,131,40}\rule{1.05pt}{4.0pt}}\put(6.00,0){\color[RGB]{233,132,42}\rule{1.05pt}{4.0pt}}\put(7.00,0){\color[RGB]{233,133,44}\rule{1.05pt}{4.0pt}}\put(8.00,0){\color[RGB]{234,134,46}\rule{1.05pt}{4.0pt}}\put(9.00,0){\color[RGB]{234,135,48}\rule{1.05pt}{4.0pt}}\put(10.00,0){\color[RGB]{234,136,50}\rule{1.05pt}{4.0pt}}\put(11.00,0){\color[RGB]{234,137,52}\rule{1.05pt}{4.0pt}}\put(12.00,0){\color[RGB]{234,139,53}\rule{1.05pt}{4.0pt}}\put(13.00,0){\color[RGB]{235,140,55}\rule{1.05pt}{4.0pt}}\put(14.00,0){\color[RGB]{235,141,57}\rule{1.05pt}{4.0pt}}\put(15.00,0){\color[RGB]{235,142,59}\rule{1.05pt}{4.0pt}}\put(16.00,0){\color[RGB]{235,143,61}\rule{1.05pt}{4.0pt}}\put(17.00,0){\color[RGB]{235,144,63}\rule{1.05pt}{4.0pt}}\put(18.00,0){\color[RGB]{236,145,65}\rule{1.05pt}{4.0pt}}\put(19.00,0){\color[RGB]{236,146,67}\rule{1.05pt}{4.0pt}}\put(20.00,0){\color[RGB]{236,147,68}\rule{1.05pt}{4.0pt}}\put(21.00,0){\color[RGB]{236,148,70}\rule{1.05pt}{4.0pt}}\put(22.00,0){\color[RGB]{236,149,72}\rule{1.05pt}{4.0pt}}\put(23.00,0){\color[RGB]{237,150,74}\rule{1.05pt}{4.0pt}}\put(24.00,0){\color[RGB]{237,152,76}\rule{1.05pt}{4.0pt}}\put(25.00,0){\color[RGB]{237,153,78}\rule{1.05pt}{4.0pt}}\put(26.00,0){\color[RGB]{237,154,80}\rule{1.05pt}{4.0pt}}\put(27.00,0){\color[RGB]{237,155,82}\rule{1.05pt}{4.0pt}}\put(28.00,0){\color[RGB]{237,156,83}\rule{1.05pt}{4.0pt}}\put(29.00,0){\color[RGB]{238,157,85}\rule{1.05pt}{4.0pt}}\put(30.00,0){\color[RGB]{238,158,87}\rule{1.05pt}{4.0pt}}\put(31.00,0){\color[RGB]{238,159,89}\rule{1.05pt}{4.0pt}}\put(32.00,0){\color[RGB]{238,160,91}\rule{1.05pt}{4.0pt}}\put(33.00,0){\color[RGB]{238,161,93}\rule{1.05pt}{4.0pt}}\put(34.00,0){\color[RGB]{239,162,95}\rule{1.05pt}{4.0pt}}\put(35.00,0){\color[RGB]{239,163,97}\rule{1.05pt}{4.0pt}}\put(36.00,0){\color[RGB]{239,165,98}\rule{1.05pt}{4.0pt}}\put(37.00,0){\color[RGB]{239,166,100}\rule{1.05pt}{4.0pt}}\put(38.00,0){\color[RGB]{239,167,102}\rule{1.05pt}{4.0pt}}\put(39.00,0){\color[RGB]{240,168,104}\rule{1.05pt}{4.0pt}}\put(40.00,0){\color[RGB]{240,169,106}\rule{1.05pt}{4.0pt}}\put(41.00,0){\color[RGB]{240,170,108}\rule{1.05pt}{4.0pt}}\put(42.00,0){\color[RGB]{240,171,110}\rule{1.05pt}{4.0pt}}\put(43.00,0){\color[RGB]{240,172,112}\rule{1.05pt}{4.0pt}}\put(44.00,0){\color[RGB]{241,173,113}\rule{1.05pt}{4.0pt}}\put(45.00,0){\color[RGB]{241,174,115}\rule{1.05pt}{4.0pt}}\put(46.00,0){\color[RGB]{241,175,117}\rule{1.05pt}{4.0pt}}\put(47.00,0){\color[RGB]{241,176,119}\rule{1.05pt}{4.0pt}}\put(48.00,0){\color[RGB]{241,178,121}\rule{1.05pt}{4.0pt}}\put(49.00,0){\color[RGB]{241,179,123}\rule{1.05pt}{4.0pt}}\put(50.00,0){\color[RGB]{242,180,125}\rule{1.05pt}{4.0pt}}\put(51.00,0){\color[RGB]{242,181,127}\rule{1.05pt}{4.0pt}}\put(52.00,0){\color[RGB]{242,182,128}\rule{1.05pt}{4.0pt}}\put(53.00,0){\color[RGB]{242,183,130}\rule{1.05pt}{4.0pt}}\put(54.00,0){\color[RGB]{242,184,132}\rule{1.05pt}{4.0pt}}\put(55.00,0){\color[RGB]{243,185,134}\rule{1.05pt}{4.0pt}}\put(56.00,0){\color[RGB]{243,186,136}\rule{1.05pt}{4.0pt}}\put(57.00,0){\color[RGB]{243,187,138}\rule{1.05pt}{4.0pt}}\put(58.00,0){\color[RGB]{243,188,140}\rule{1.05pt}{4.0pt}}\put(59.00,0){\color[RGB]{243,189,142}\rule{1.05pt}{4.0pt}}\put(60.00,0){\color[RGB]{244,191,143}\rule{1.05pt}{4.0pt}}\put(61.00,0){\color[RGB]{244,192,145}\rule{1.05pt}{4.0pt}}\put(62.00,0){\color[RGB]{244,193,147}\rule{1.05pt}{4.0pt}}\put(63.00,0){\color[RGB]{244,194,149}\rule{1.05pt}{4.0pt}}\put(64.00,0){\color[RGB]{244,195,151}\rule{1.05pt}{4.0pt}}\put(65.00,0){\color[RGB]{245,196,153}\rule{1.05pt}{4.0pt}}\put(66.00,0){\color[RGB]{245,197,155}\rule{1.05pt}{4.0pt}}\put(67.00,0){\color[RGB]{245,198,157}\rule{1.05pt}{4.0pt}}\put(68.00,0){\color[RGB]{245,199,158}\rule{1.05pt}{4.0pt}}\put(69.00,0){\color[RGB]{245,200,160}\rule{1.05pt}{4.0pt}}\put(70.00,0){\color[RGB]{246,201,162}\rule{1.05pt}{4.0pt}}\put(71.00,0){\color[RGB]{246,202,164}\rule{1.05pt}{4.0pt}}\put(72.00,0){\color[RGB]{246,204,166}\rule{1.05pt}{4.0pt}}\put(73.00,0){\color[RGB]{246,205,168}\rule{1.05pt}{4.0pt}}\put(74.00,0){\color[RGB]{246,206,170}\rule{1.05pt}{4.0pt}}\put(75.00,0){\color[RGB]{246,207,172}\rule{1.05pt}{4.0pt}}\put(76.00,0){\color[RGB]{247,208,173}\rule{1.05pt}{4.0pt}}\put(77.00,0){\color[RGB]{247,209,175}\rule{1.05pt}{4.0pt}}\put(78.00,0){\color[RGB]{247,210,177}\rule{1.05pt}{4.0pt}}\put(79.00,0){\color[RGB]{247,211,179}\rule{1.05pt}{4.0pt}}\put(80.00,0){\color[RGB]{247,212,181}\rule{1.05pt}{4.0pt}}\put(81.00,0){\color[RGB]{248,213,183}\rule{1.05pt}{4.0pt}}\put(82.00,0){\color[RGB]{248,214,185}\rule{1.05pt}{4.0pt}}\put(83.00,0){\color[RGB]{248,215,187}\rule{1.05pt}{4.0pt}}\put(84.00,0){\color[RGB]{248,217,188}\rule{1.05pt}{4.0pt}}\put(85.00,0){\color[RGB]{248,218,190}\rule{1.05pt}{4.0pt}}\put(86.00,0){\color[RGB]{249,219,192}\rule{1.05pt}{4.0pt}}\put(87.00,0){\color[RGB]{249,220,194}\rule{1.05pt}{4.0pt}}\put(88.00,0){\color[RGB]{249,221,196}\rule{1.05pt}{4.0pt}}\put(89.00,0){\color[RGB]{249,222,198}\rule{1.05pt}{4.0pt}}\put(90.00,0){\color[RGB]{249,223,200}\rule{1.05pt}{4.0pt}}\put(91.00,0){\color[RGB]{250,224,202}\rule{1.05pt}{4.0pt}}\put(92.00,0){\color[RGB]{250,225,203}\rule{1.05pt}{4.0pt}}\put(93.00,0){\color[RGB]{250,226,205}\rule{1.05pt}{4.0pt}}\put(94.00,0){\color[RGB]{250,227,207}\rule{1.05pt}{4.0pt}}\put(95.00,0){\color[RGB]{250,228,209}\rule{1.05pt}{4.0pt}}\put(96.00,0){\color[RGB]{250,230,211}\rule{1.05pt}{4.0pt}}\put(97.00,0){\color[RGB]{251,231,213}\rule{1.05pt}{4.0pt}}\put(98.00,0){\color[RGB]{251,232,215}\rule{1.05pt}{4.0pt}}\put(99.00,0){\color[RGB]{251,233,217}\rule{1.05pt}{4.0pt}}\put(100.00,0){\color[RGB]{251,234,218}\rule{1.05pt}{4.0pt}}\put(101.00,0){\color[RGB]{251,235,220}\rule{1.05pt}{4.0pt}}\put(102.00,0){\color[RGB]{252,236,222}\rule{1.05pt}{4.0pt}}\put(103.00,0){\color[RGB]{252,237,224}\rule{1.05pt}{4.0pt}}\put(104.00,0){\color[RGB]{252,238,226}\rule{1.05pt}{4.0pt}}\put(105.00,0){\color[RGB]{252,239,228}\rule{1.05pt}{4.0pt}}\put(106.00,0){\color[RGB]{252,240,230}\rule{1.05pt}{4.0pt}}\put(107.00,0){\color[RGB]{253,241,232}\rule{1.05pt}{4.0pt}}\put(108.00,0){\color[RGB]{253,243,233}\rule{1.05pt}{4.0pt}}\put(109.00,0){\color[RGB]{253,244,235}\rule{1.05pt}{4.0pt}}\put(110.00,0){\color[RGB]{253,245,237}\rule{1.05pt}{4.0pt}}\put(111.00,0){\color[RGB]{253,246,239}\rule{1.05pt}{4.0pt}}\put(112.00,0){\color[RGB]{254,247,241}\rule{1.05pt}{4.0pt}}\put(113.00,0){\color[RGB]{254,248,243}\rule{1.05pt}{4.0pt}}\put(114.00,0){\color[RGB]{254,249,245}\rule{1.05pt}{4.0pt}}\put(115.00,0){\color[RGB]{254,250,247}\rule{1.05pt}{4.0pt}}\put(116.00,0){\color[RGB]{254,251,248}\rule{1.05pt}{4.0pt}}\put(117.00,0){\color[RGB]{255,252,250}\rule{1.05pt}{4.0pt}}\put(118.00,0){\color[RGB]{255,253,252}\rule{1.05pt}{4.0pt}}\put(119.00,0){\color[RGB]{255,254,254}\rule{1.05pt}{4.0pt}}\put(120.00,0){\color[RGB]{254,255,255}\rule{1.05pt}{4.0pt}}\put(121.00,0){\color[RGB]{253,254,254}\rule{1.05pt}{4.0pt}}\put(122.00,0){\color[RGB]{251,253,254}\rule{1.05pt}{4.0pt}}\put(123.00,0){\color[RGB]{250,252,254}\rule{1.05pt}{4.0pt}}\put(124.00,0){\color[RGB]{248,251,253}\rule{1.05pt}{4.0pt}}\put(125.00,0){\color[RGB]{247,250,253}\rule{1.05pt}{4.0pt}}\put(126.00,0){\color[RGB]{246,249,252}\rule{1.05pt}{4.0pt}}\put(127.00,0){\color[RGB]{244,248,252}\rule{1.05pt}{4.0pt}}\put(128.00,0){\color[RGB]{243,247,251}\rule{1.05pt}{4.0pt}}\put(129.00,0){\color[RGB]{241,246,251}\rule{1.05pt}{4.0pt}}\put(130.00,0){\color[RGB]{240,245,251}\rule{1.05pt}{4.0pt}}\put(131.00,0){\color[RGB]{238,244,250}\rule{1.05pt}{4.0pt}}\put(132.00,0){\color[RGB]{237,243,250}\rule{1.05pt}{4.0pt}}\put(133.00,0){\color[RGB]{235,242,249}\rule{1.05pt}{4.0pt}}\put(134.00,0){\color[RGB]{234,241,249}\rule{1.05pt}{4.0pt}}\put(135.00,0){\color[RGB]{232,240,249}\rule{1.05pt}{4.0pt}}\put(136.00,0){\color[RGB]{231,239,248}\rule{1.05pt}{4.0pt}}\put(137.00,0){\color[RGB]{229,238,248}\rule{1.05pt}{4.0pt}}\put(138.00,0){\color[RGB]{228,237,247}\rule{1.05pt}{4.0pt}}\put(139.00,0){\color[RGB]{227,236,247}\rule{1.05pt}{4.0pt}}\put(140.00,0){\color[RGB]{225,235,246}\rule{1.05pt}{4.0pt}}\put(141.00,0){\color[RGB]{224,234,246}\rule{1.05pt}{4.0pt}}\put(142.00,0){\color[RGB]{222,233,246}\rule{1.05pt}{4.0pt}}\put(143.00,0){\color[RGB]{221,232,245}\rule{1.05pt}{4.0pt}}\put(144.00,0){\color[RGB]{219,232,245}\rule{1.05pt}{4.0pt}}\put(145.00,0){\color[RGB]{218,231,244}\rule{1.05pt}{4.0pt}}\put(146.00,0){\color[RGB]{216,230,244}\rule{1.05pt}{4.0pt}}\put(147.00,0){\color[RGB]{215,229,244}\rule{1.05pt}{4.0pt}}\put(148.00,0){\color[RGB]{213,228,243}\rule{1.05pt}{4.0pt}}\put(149.00,0){\color[RGB]{212,227,243}\rule{1.05pt}{4.0pt}}\put(150.00,0){\color[RGB]{211,226,242}\rule{1.05pt}{4.0pt}}\put(151.00,0){\color[RGB]{209,225,242}\rule{1.05pt}{4.0pt}}\put(152.00,0){\color[RGB]{208,224,241}\rule{1.05pt}{4.0pt}}\put(153.00,0){\color[RGB]{206,223,241}\rule{1.05pt}{4.0pt}}\put(154.00,0){\color[RGB]{205,222,241}\rule{1.05pt}{4.0pt}}\put(155.00,0){\color[RGB]{203,221,240}\rule{1.05pt}{4.0pt}}\put(156.00,0){\color[RGB]{202,220,240}\rule{1.05pt}{4.0pt}}\put(157.00,0){\color[RGB]{200,219,239}\rule{1.05pt}{4.0pt}}\put(158.00,0){\color[RGB]{199,218,239}\rule{1.05pt}{4.0pt}}\put(159.00,0){\color[RGB]{197,217,239}\rule{1.05pt}{4.0pt}}\put(160.00,0){\color[RGB]{196,216,238}\rule{1.05pt}{4.0pt}}\put(161.00,0){\color[RGB]{194,215,238}\rule{1.05pt}{4.0pt}}\put(162.00,0){\color[RGB]{193,214,237}\rule{1.05pt}{4.0pt}}\put(163.00,0){\color[RGB]{192,213,237}\rule{1.05pt}{4.0pt}}\put(164.00,0){\color[RGB]{190,212,236}\rule{1.05pt}{4.0pt}}\put(165.00,0){\color[RGB]{189,211,236}\rule{1.05pt}{4.0pt}}\put(166.00,0){\color[RGB]{187,210,236}\rule{1.05pt}{4.0pt}}\put(167.00,0){\color[RGB]{186,209,235}\rule{1.05pt}{4.0pt}}\put(168.00,0){\color[RGB]{184,209,235}\rule{1.05pt}{4.0pt}}\put(169.00,0){\color[RGB]{183,208,234}\rule{1.05pt}{4.0pt}}\put(170.00,0){\color[RGB]{181,207,234}\rule{1.05pt}{4.0pt}}\put(171.00,0){\color[RGB]{180,206,234}\rule{1.05pt}{4.0pt}}\put(172.00,0){\color[RGB]{178,205,233}\rule{1.05pt}{4.0pt}}\put(173.00,0){\color[RGB]{177,204,233}\rule{1.05pt}{4.0pt}}\put(174.00,0){\color[RGB]{176,203,232}\rule{1.05pt}{4.0pt}}\put(175.00,0){\color[RGB]{174,202,232}\rule{1.05pt}{4.0pt}}\put(176.00,0){\color[RGB]{173,201,231}\rule{1.05pt}{4.0pt}}\put(177.00,0){\color[RGB]{171,200,231}\rule{1.05pt}{4.0pt}}\put(178.00,0){\color[RGB]{170,199,231}\rule{1.05pt}{4.0pt}}\put(179.00,0){\color[RGB]{168,198,230}\rule{1.05pt}{4.0pt}}\put(180.00,0){\color[RGB]{167,197,230}\rule{1.05pt}{4.0pt}}\put(181.00,0){\color[RGB]{165,196,229}\rule{1.05pt}{4.0pt}}\put(182.00,0){\color[RGB]{164,195,229}\rule{1.05pt}{4.0pt}}\put(183.00,0){\color[RGB]{162,194,229}\rule{1.05pt}{4.0pt}}\put(184.00,0){\color[RGB]{161,193,228}\rule{1.05pt}{4.0pt}}\put(185.00,0){\color[RGB]{159,192,228}\rule{1.05pt}{4.0pt}}\put(186.00,0){\color[RGB]{158,191,227}\rule{1.05pt}{4.0pt}}\put(187.00,0){\color[RGB]{157,190,227}\rule{1.05pt}{4.0pt}}\put(188.00,0){\color[RGB]{155,189,226}\rule{1.05pt}{4.0pt}}\put(189.00,0){\color[RGB]{154,188,226}\rule{1.05pt}{4.0pt}}\put(190.00,0){\color[RGB]{152,187,226}\rule{1.05pt}{4.0pt}}\put(191.00,0){\color[RGB]{151,186,225}\rule{1.05pt}{4.0pt}}\put(192.00,0){\color[RGB]{149,186,225}\rule{1.05pt}{4.0pt}}\put(193.00,0){\color[RGB]{148,185,224}\rule{1.05pt}{4.0pt}}\put(194.00,0){\color[RGB]{146,184,224}\rule{1.05pt}{4.0pt}}\put(195.00,0){\color[RGB]{145,183,224}\rule{1.05pt}{4.0pt}}\put(196.00,0){\color[RGB]{143,182,223}\rule{1.05pt}{4.0pt}}\put(197.00,0){\color[RGB]{142,181,223}\rule{1.05pt}{4.0pt}}\put(198.00,0){\color[RGB]{141,180,222}\rule{1.05pt}{4.0pt}}\put(199.00,0){\color[RGB]{139,179,222}\rule{1.05pt}{4.0pt}}\put(200.00,0){\color[RGB]{138,178,221}\rule{1.05pt}{4.0pt}}\put(201.00,0){\color[RGB]{136,177,221}\rule{1.05pt}{4.0pt}}\put(202.00,0){\color[RGB]{135,176,221}\rule{1.05pt}{4.0pt}}\put(203.00,0){\color[RGB]{133,175,220}\rule{1.05pt}{4.0pt}}\put(204.00,0){\color[RGB]{132,174,220}\rule{1.05pt}{4.0pt}}\put(205.00,0){\color[RGB]{130,173,219}\rule{1.05pt}{4.0pt}}\put(206.00,0){\color[RGB]{129,172,219}\rule{1.05pt}{4.0pt}}\put(207.00,0){\color[RGB]{127,171,219}\rule{1.05pt}{4.0pt}}\put(208.00,0){\color[RGB]{126,170,218}\rule{1.05pt}{4.0pt}}\put(209.00,0){\color[RGB]{124,169,218}\rule{1.05pt}{4.0pt}}\put(210.00,0){\color[RGB]{123,168,217}\rule{1.05pt}{4.0pt}}\put(211.00,0){\color[RGB]{122,167,217}\rule{1.05pt}{4.0pt}}\put(212.00,0){\color[RGB]{120,166,216}\rule{1.05pt}{4.0pt}}\put(213.00,0){\color[RGB]{119,165,216}\rule{1.05pt}{4.0pt}}\put(214.00,0){\color[RGB]{117,164,216}\rule{1.05pt}{4.0pt}}\put(215.00,0){\color[RGB]{116,163,215}\rule{1.05pt}{4.0pt}}\put(216.00,0){\color[RGB]{114,163,215}\rule{1.05pt}{4.0pt}}\put(217.00,0){\color[RGB]{113,162,214}\rule{1.05pt}{4.0pt}}\put(218.00,0){\color[RGB]{111,161,214}\rule{1.05pt}{4.0pt}}\put(219.00,0){\color[RGB]{110,160,214}\rule{1.05pt}{4.0pt}}\put(220.00,0){\color[RGB]{108,159,213}\rule{1.05pt}{4.0pt}}\put(221.00,0){\color[RGB]{107,158,213}\rule{1.05pt}{4.0pt}}\put(222.00,0){\color[RGB]{106,157,212}\rule{1.05pt}{4.0pt}}\put(223.00,0){\color[RGB]{104,156,212}\rule{1.05pt}{4.0pt}}\put(224.00,0){\color[RGB]{103,155,211}\rule{1.05pt}{4.0pt}}\put(225.00,0){\color[RGB]{101,154,211}\rule{1.05pt}{4.0pt}}\put(226.00,0){\color[RGB]{100,153,211}\rule{1.05pt}{4.0pt}}\put(227.00,0){\color[RGB]{98,152,210}\rule{1.05pt}{4.0pt}}\put(228.00,0){\color[RGB]{97,151,210}\rule{1.05pt}{4.0pt}}\put(229.00,0){\color[RGB]{95,150,209}\rule{1.05pt}{4.0pt}}\put(230.00,0){\color[RGB]{94,149,209}\rule{1.05pt}{4.0pt}}\put(231.00,0){\color[RGB]{92,148,209}\rule{1.05pt}{4.0pt}}\put(232.00,0){\color[RGB]{91,147,208}\rule{1.05pt}{4.0pt}}\put(233.00,0){\color[RGB]{89,146,208}\rule{1.05pt}{4.0pt}}\put(234.00,0){\color[RGB]{88,145,207}\rule{1.05pt}{4.0pt}}\put(235.00,0){\color[RGB]{87,144,207}\rule{1.05pt}{4.0pt}}\put(236.00,0){\color[RGB]{85,143,206}\rule{1.05pt}{4.0pt}}\put(237.00,0){\color[RGB]{84,142,206}\rule{1.05pt}{4.0pt}}\put(238.00,0){\color[RGB]{82,141,206}\rule{1.05pt}{4.0pt}}\put(239.00,0){\color[RGB]{81,140,205}\rule{1.05pt}{4.0pt}}\put(0,0){\framebox(240.0,4.0){}}\put(0.0,0){\line(0,-1){1.5}}\put(0.0,-2.3){\makebox(0,0)[t]{\tiny $-100\%$}}\put(27.1,0){\line(0,-1){1.5}}\put(27.1,-2.3){\makebox(0,0)[t]{\tiny $-50\%$}}\put(90.0,0){\line(0,-1){1.5}}\put(90.0,-2.3){\makebox(0,0)[t]{\tiny $-10\%$}}\put(120.0,0){\line(0,-1){1.5}}\put(120.0,-2.3){\makebox(0,0)[t]{\tiny 0}}\put(150.0,0){\line(0,-1){1.5}}\put(150.0,-2.3){\makebox(0,0)[t]{\tiny $+10\%$}}\put(240.0,0){\line(0,-1){1.5}}\put(240.0,-2.3){\makebox(0,0)[t]{\tiny $+50\%$}}\end{picture}\par}
\par\vspace{1pt}\noindent\begin{minipage}{\textwidth}\centering\scriptsize \mbox{Tool calls: mean accuracy on the BFCL call and no-call sets.}\hspace{1.2em} \mbox{$^{*}$Call set only: the model almost never calls a tool.} \hspace{1.2em} \mbox{Captions: CIDEr-D $\times$100} \hspace{1.2em} \hspace{5em} \mbox{\textbf{Bold}: best in the column.}\hspace{1.2em} \mbox{Underlined: best among specialized models}\hspace{1.2em} \mbox{--: text-only model.}\hspace{1.2em} \mbox{Avg.: mean of the six general skills.}\hspace{1.2em} \mbox{Our fine-tunes: from the 1-epoch pointing checkpoints.}\end{minipage}\par
\caption{General skills before and after fine-tuning for pointing. Grey rows are the released models. Each fine-tune or earlier specialist sits under the model it was trained from, and its color shows the change relative to that model's score. Fine-tuning on pointing alone loses many skills, and so do the earlier specialists. One more epoch of self-replay brings most of them back close to the released model. Our fine-tunes' Point uses our decoding scheme, and Avg.\ is the mean of the six general skills. Table~\ref{tab:s-evaltab} describes how each benchmark is graded, and Table~\ref{tab:s-t5} adds the JSON fine-tunes and larger models.}
\label{tab:capability}
\end{table*}

\begin{newtext}{}
\section{General skills and self-replay}
\label{sec:retention}

We test every model on seven general tasks: TextVQA~\cite{singh2019textvqa}, RealWorldQA~\cite{xai2024realworldqa}, Flickr30k
captions~\cite{young2014flickr30k} (Karpathy test split~\cite{karpathy2015deep}, CIDEr-D~\cite{vedantam2015cider}), GSM8K~\cite{cobbe2021gsm8k}, IFEval~\cite{zhou2023ifeval}, RefCOCOg boxes
with the released box prompt, and tool calls on the Berkeley Function Calling Leaderboard (BFCL~v4)~\cite{patil2025bfcl}. A drop is significant when the paired bootstrap
interval against the released model lies below zero (Appendix~\ref{sec:s-scoring}).

\paragraph{Pointing-only fine-tuning degrades general skills.}
Every pointing-only fine-tune loses skills, most with coordinate tokens. Gemma~4 E2B's RealWorldQA accuracy falls from 51.0\%
to 0.9\%, and Qwen3.5-2B with coordinate tokens writes coordinate tokens in 95\% of its answers to non-pointing questions. The
fine-tunes find almost no RefCOCOg boxes (0.0\% to 2.8\%), except Qwen3.5-2B with JSON (36.0\%, against 85.5\% for its released
model). With coordinate tokens, every model loses 14.9 to 88.8 points on BFCL (Table~\ref{tab:capability}). Table~\ref{tab:s-t5}
adds the JSON fine-tunes, Gemma~4 E4B and Qwen3.5-9B.

\paragraph{Self-replay.}
\label{sec:replay}
Following pseudo-rehearsal~\cite{robins1995catastrophic}, self-synthesized rehearsal~\cite{huang2024ssr} and self-distillation fine-tuning~\cite{yang2024sdft}, we
train the finished coordinate-token adapter for one more epoch on the released model's own answers to non-pointing prompts,
mixed with as many pointing examples so that it keeps pointing. The 17{,}205 prompts come from training splits only: scene-text reading,
questions on scenes, charts and diagrams, VQAv2 questions and captions on COCO train2014 photographs, GSM8K train problems, chat
turns, word questions about the targets of pointing photographs, 2{,}000 box requests on Open Images photographs and 1{,}000
tool-call requests from Glaive function calling, with every BFCL function name and near-duplicate question removed; none is
shared with an evaluation set. Because the targets are the released model's own answers, self-replay brings back its behavior,
including its mistakes.

\paragraph{Self-replay restores the skills.}
On Qwen3.5-2B, OCR, question answering, math and instruction following return to the released scores within noise, detection
returns from 0.0\% to 85.4\% (released 85.5\%), tool calling from 0.0\% to 72.1\% (released 74.0\%), and no answer contains a
coordinate token any more (Table~\ref{tab:capability}). Only captions stay more than 3 points below the released model (38.1 against 49.1 CIDEr-D),
and PointArena is kept (68.0, against 68.0 before). On Gemma~4 E2B, self-replay also restores every general skill, including
detection (26.8\%, released 21.4\%) and tool calling (87.7\%, released 87.9\%), but PointArena drops from 54.7 to 51.3, a
significant loss of 3.5 points.
\end{newtext}
\space%
\begin{newtext}{}
\section{Discussion}
\label{sec:discussion}

\paragraph{A pointing output for any generalist.}
Agentic and embodied systems need one model that can point and also call tools. Our results show that a generalist can take on a specialist's pointing output without giving up its other skills. A LoRA adapter trained on about 50{,}000 public examples, in under two days on one H100, teaches the two-token output (Table~\ref{tab:cost}), and one more epoch of self-replay brings back the general skills that pointing-only training removes (Section~\ref{sec:retention}). Qwen3.5-2B with coordinate tokens then points about as accurately and as fast as Moondream~3.1, a dedicated pointing model, at 68.0\% after one epoch against 67.4\% on PointArena and 4.8 against 5.0\,ms per added point (Tables~\ref{tab:speed} and~\ref{tab:capability}). After self-replay it also calls tools and solves math problems far better, at 72.1\% against 47.7\% on BFCL and 77.6\% against 6.5\% on GSM8K. Any generalist that already locates objects can adopt the schema, with the answers converted to the coordinates it already uses (Section~\ref{sec:data}).

\paragraph{Where the remaining time goes.}
Coordinate tokens change where a request spends its time. With the released formats and JSON, decoding takes 22\% to 33\% of a one-point request on the 2B models and most of a 16-point request. With coordinate tokens it takes 4\%, and preprocessing and prefill make up the rest: 113 of Qwen3.5-2B's 118\,ms and 210 of Gemma~4 E2B's 218\,ms (Table~\ref{tab:speed}). Once the answer is short, faster requests have to come from the input side. Moondream~3.1 spends 21\,ms on preprocessing in its in-process engine, against 61 to 83\,ms behind vLLM's server, and the image encoder takes about 110 of Gemma~4 E2B's 127\,ms of prefill. Faster preprocessing in the engine and fewer image tokens are therefore the next levers for natively multimodal models, together with one token per point for answers with many points.

\paragraph{Future work.}
The next step is a single decoding step per point. With coordinate tokens, decoding still takes 39\% to 40\% of a 16-point request (Table~\ref{tab:s-16pt}), so halving the steps per point would cut such a request by about a fifth. One route is one token per point. Another is hybrid decoding. Our decoding scheme already changes the rule only for coordinate tokens, and LocateAnything writes all coordinates of a point in one forward pass with multi-token prediction~\cite{wang2026locateanything}. Beyond locations, dedicated tokens could stand for actions, as in RT-2~\cite{brohan2023rt2}. A click token, for example, could wrap a point and trigger the command at that location, so an agent acts in a few tokens.
 
\paragraph{Limitations.}
Released models use their closest published prompts and our fine-tunes use ours, so the two differ in prompt as well as in weights (Table~\ref{tab:s-prompts}).
We study two model families, with fine-tunes of \sizeRange{} models, and do not apply the method to earlier VLMs.
Main runs use one seed; two more seeds land within 2.4 points (Section~\ref{sec:impl}).
Our PointArena evaluation excludes the steerable items, which give pixel coordinates in the prompt, so we do not test whether fine-tuning changes how a model reads other coordinate conventions.
\end{newtext}
\space%
\begin{newtext}{}
\section{Conclusion}
\label{sec:conclusion}

A current open-weight generalist can write a specialist's pointing output
without full fine-tuning on millions of examples. A LoRA adapter, trained
on about 50{,}000 public examples in under two days on one GPU, teaches four
Gemma~4 and Qwen3.5 models to write a point as two dedicated coordinate
tokens. Each added point then takes 91--93\% less time than with the released
models, and PointArena accuracy rises by 4.5 to 18.4 points.

Pointing-only training removes much of a model's general ability. One more
epoch of self-replay on the released model's own answers, applied to the
one-epoch adapters, restores most of it, including detection and tool
calling. Qwen3.5-2B keeps its pointing accuracy, and Gemma~4 E2B loses 3.5
points (Section~\ref{sec:retention}). One open model can then point, answer
questions and call tools. We release the pipeline we used, so others can replicate and continue this work.
\end{newtext}
\space%
\space%
\FloatBarrier%
{
    \small
    \bibliographystyle{ieeenat_fullname_url}
    \bibliography{refs}
}

\clearpage
\appendix
\onecolumn
\raggedbottom
\setlength{\textfloatsep}{20pt plus 2pt minus 4pt}\setlength{\floatsep}{12pt plus 2pt minus 2pt}\setlength{\abovecaptionskip}{10pt}%
\setlist{nosep,leftmargin=1.2em}
\renewcommand{\topfraction}{0.9}\renewcommand{\bottomfraction}{0.8}\renewcommand{\textfraction}{0.07}\renewcommand{\floatpagefraction}{0.8}\renewcommand{\dbltopfraction}{0.9}\renewcommand{\dblfloatpagefraction}{0.8}
\makeatletter\setlength{\@fptop}{0pt}\makeatother
\section{Data}\label{sec:s-data}
\subsection{Why these datasets}\label{sec:s-why}
\begin{figure}[H]
\centering
\typeout{S1_COMBINED_WIDTH_PT=\the\dimexpr\linewidth*96/100\relax}
\begin{overpic}[width=0.96\linewidth]{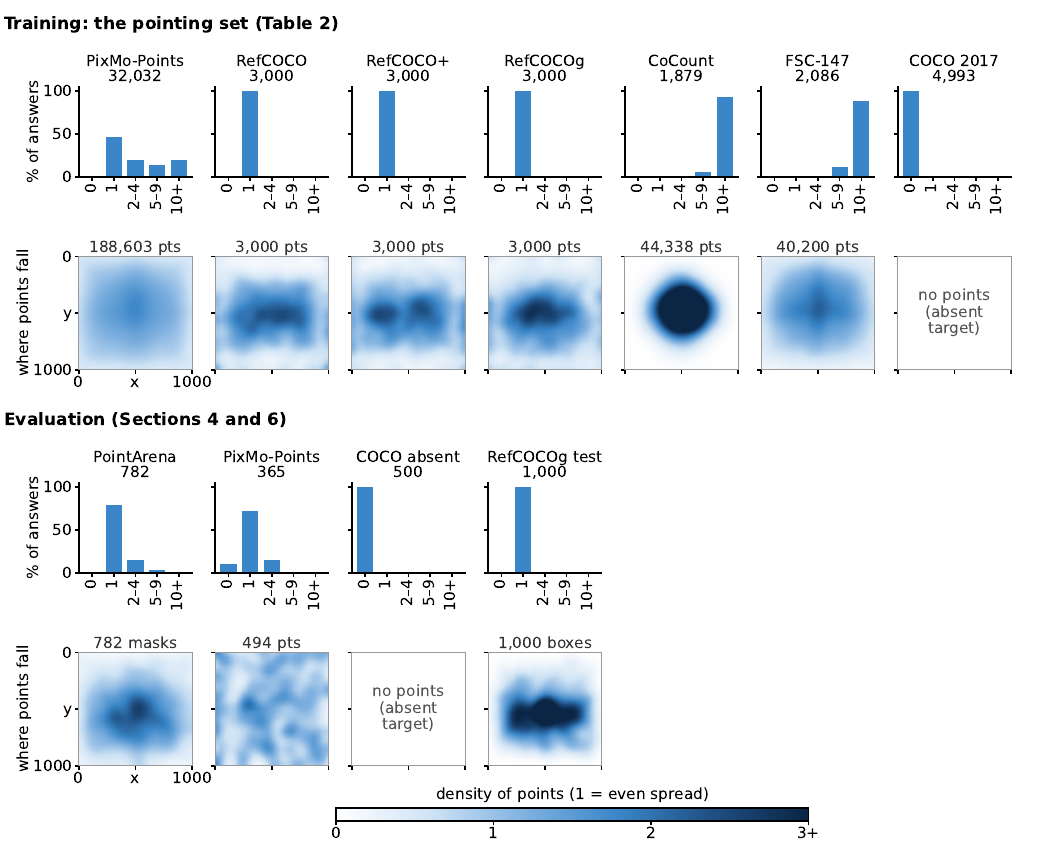}
\put(57,25){\begin{minipage}{0.42\linewidth}\centering
{\fontsize{8}{9.4}\selectfont\setlength{\tabcolsep}{2.5pt}
\sbox{\sOneBox}{\begin{tabular}{@{}llrr@{}}
\toprule
& & \multicolumn{2}{c@{}}{Share (\%)} \\
\cmidrule(l){3-4}
Source & What it teaches & examples & points \\
\midrule
PixMo-Points & names; 1 or many & 64.1 & 66.8 \\
RefCOCO & one referred object & 6.0 & 1.1 \\
RefCOCO+ & one referred object & 6.0 & 1.1 \\
RefCOCOg & longer phrases & 6.0 & 1.1 \\
CoCount & dense counting & 3.8 & 15.7 \\
FSC-147 & dense counting & 4.2 & 14.2 \\
COCO 2017 & absent target & 10.0 & 0.0 \\
\midrule
Total & & 100.0 & 100.0 \\
\bottomrule
\end{tabular}}\typeout{S1_TABLE_WIDTH_PT=\the\wd\sOneBox}\usebox{\sOneBox}}
\end{minipage}}
\end{overpic}
\caption{Point-count distributions, spatial densities and the 49{,}990-row training mix. The upper block shows the seven training sources; the lower block shows the evaluation sets. Bars give the share of answers with 0, 1, 2--4, 5--9 or 10+ points. Heatmaps show relative density on a normalized $1000\times1000$ grid (1 = even spread). Locations are the points, except box centers for RefCOCOg and the answer masks for PointArena. The lower-right table gives each source, what it teaches, and its share of the training examples and of the points.}
\label{fig:s-points}\label{tab:s-mix}
\end{figure}

We chose the sources for three properties: how many points an answer has, where the points fall, and what the request asks for (Figure~\ref{fig:s-points}). No single source covers all three, so the pointing set combines seven.

PixMo-Points~\cite{deitke2025molmo} is the largest contributor. It was built to teach pointing, and it has the widest mix, with answers of 1 to 40 points. Its points are the most evenly spread over the image, and its labels name objects, parts, regions and text. The spread matters because the other sources concentrate near the center, and a model trained only on them could learn to favor the center and overfit to their layout. Each of the other sources adds one case. The RefCOCO sources~\cite{yu2016refcoco,mao2016refcocog} ask for one object described by a phrase. CoCount~\cite{huang2026countex} and FSC-147~\cite{ranjan2021fsc147} ask for every instance in a dense scene. COCO 2017~\cite{lin2014coco} asks for an object that is not there. Without it, every training answer has at least one point and a model may not learn how to abstain. The COCO absent evaluation set tests whether a model abstains (Section~\ref{sec:s-evalsets}).

\subsection{How the sets were built and scored}\label{sec:s-cards}\label{sec:s-evalsets}

All training sources come from training splits. Each photograph gives at most one example, with one target picked at random. The sources store locations as points, dots or masks. We keep points and dots as they are, and for a mask we take the pixel deepest inside it. We leave out targets with more than 40 points. We also skip photographs that are in an evaluation set or are near-duplicates of one. This check has to cross datasets, because one photograph can appear in several. After training, we found one case the check missed. COCO 2017 train holds many COCO val2014 photographs, and 22 COCO absent photographs ended up in the training set (20 training, 2 validation). Those duplicates had a different target than in the evaluation, and without them no score in Table~\ref{tab:pr} changes by more than 0.5 percentage points. The released code now includes these checks.

Table~\ref{tab:s-evaltab} lists the evaluation benchmarks behind Tables~\ref{tab:pr} and~\ref{tab:capability}. Pointing items also use the standardized training prompt for our fine-tunes, so ``Point to all the apples in the image.'' becomes ``point: apples in the image''.

\begin{table}[H]
\centering\small\setlength{\tabcolsep}{5pt}
\begin{tabular}{@{}lllr@{}}
\toprule
Column & Benchmark (split) & Score & Items \\
\midrule
\multicolumn{4}{@{}l}{\textbf{Table~\ref{tab:pr}}} \\
PointArena & PointArena~\cite{cheng2025pointarena} (released) & official rule & 782 of 982 \\
PixMo-Points & PixMo-Points~\cite{deitke2025molmo} (test) & points inside the marked region & 365 of 436 \\
COCO absent & COCO~\cite{lin2014coco} (val2014) & answer has no point & 500 \\
\addlinespace[3pt]
\multicolumn{4}{@{}l}{\textbf{Table~\ref{tab:capability}}} \\
Detect & RefCOCOg~\cite{mao2016refcocog} (UMD test~\cite{nagaraja2016context}) & boxes at intersection over union (IoU) 0.5 & 1{,}000 of 5{,}023 \\
Questions & RealWorldQA~\cite{xai2024realworldqa} (released) & accuracy & 762 of 765 \\
Reading text & TextVQA~\cite{singh2019textvqa} (val) & VQA accuracy & 1{,}000 of 5{,}000 \\
Captions & Flickr30k~\cite{young2014flickr30k} (Karpathy test~\cite{karpathy2015deep}) & CIDEr-D $\times$100~\cite{vedantam2015cider} & 1{,}000 \\
Math & GSM8K~\cite{cobbe2021gsm8k} (test) & exact match & 1{,}319 \\
Instructions & IFEval~\cite{zhou2023ifeval} (released) & prompt-level strict accuracy & 541 \\
Tool calls & BFCL v4~\cite{patil2025bfcl} (simple, no-call) & mean of call and no-call accuracy & 640 \\
\bottomrule
\end{tabular}
\caption{The benchmark behind each column of Tables~\ref{tab:pr} and~\ref{tab:capability}, with its score and the number of items scored. ``Of'' gives the number in the split.}
\label{tab:s-evaltab}\label{tab:s-skills}
\end{table}

Five benchmarks score fewer items than their split holds. PointArena leaves out its 200 steerable items. For PixMo-Points, 71 items could not be scored because their photographs could no longer be fetched. In RealWorldQA, 3 questions share an id with another question. For RefCOCOg and TextVQA, we score 1{,}000 items sampled at random with a fixed seed because of limited compute. COCO absent asks for a category that is not in the photograph but belongs to the same supercategory as an object that is. For BFCL, we count a tool call written as plain text as a call, which BFCL's own reader misses. This lowers Moondream~3.1 from 50.0\% to 47.7\% and the Qwen3.5-2B and 9B JSON fine-tunes from 61.3\% to 28.5\% and from 85.8\% to 82.0\%. The released code holds the seeds and conditions for all of these choices.
\FloatBarrier

\DeclareFontFamily{OMS}{ntxtt}{}
\DeclareFontShape{OMS}{ntxtt}{m}{n}{<->ssub*cmsy/m/n}{}
\section{Method details}\label{sec:s-method}

\subsection{Pointing in older and newer model generations}\label{sec:s-earlier}
This paper starts from current models (Section~\ref{sec:setup}) rather than training older ones for pointing. Table~\ref{tab:s-gen} compares two generations of each family under the same prompt (Table~\ref{tab:s-prompts}) and graders: the newer models locate objects well before our fine-tune, especially Gemma~4.

\begin{table}[H]
\centering\small\setlength{\tabcolsep}{5pt}
\sbox{\sSevenBox}{\begin{tabular}{@{}lrr@{}}
\toprule
Model & PointArena & RefCOCOg \\
\midrule
\logoG Gemma~3 12B & 15.6 & 0.4 \\
\logoG Gemma~4 12B & 70.5$^{*}$ & 81.5$^{*}$ \\
\logoQ Qwen2.5-VL-7B & 61.5 & 87.0 \\
\logoQ Qwen3.5-9B & 70.3$^{*}$ & 89.1$^{*}$ \\
\bottomrule
\end{tabular}}
\usebox{\sSevenBox}\par
\vspace{2pt}
\begin{minipage}{\wd\sSevenBox}\footnotesize\raggedright
$^{*}$Higher than the older generation of the same family (exact McNemar test, Holm-corrected, $p < 0.05$).
\end{minipage}
\caption{Object localization accuracy for older and newer released models. Cells give accuracy (\%, higher is better) under the same prompt and graders. PointArena uses all 982 items and its official rule; RefCOCOg requires box IoU $\geq 0.5$.}
\label{tab:s-gen}
\end{table}

In Molmo's counting ablation, 1{,}000 added point tokens did substantially worse than plain-text coordinates~\cite{deitke2025molmo}. Our coordinate-token fine-tunes come within 2.3 percentage points of JSON after three epochs (Table~\ref{tab:pr}). We believe the released models explain much of the difference. They already locate objects on a 0--1000 grid (Table~\ref{tab:s-gen}), so the adapter only has to teach a shorter way to write a location, and each coordinate token starts from the average of the model's digit embeddings plus a pattern that encodes its value (Section~\ref{sec:s-init}). This remains a hypothesis, because we did not train the earlier generations.

\subsection{The coordinate tokens}\label{sec:s-init}
Section~\ref{sec:coordtok} gives the answer format. Table~\ref{tab:s-token-recipe} gives the exact vocabulary recipe.
\begin{table}[H]
\centering\small\setlength{\tabcolsep}{4pt}
\begin{tabularx}{\linewidth}{@{}p{0.19\linewidth}>{\raggedright\arraybackslash}X>{\raggedright\arraybackslash}X p{0.25\linewidth}@{}}
\toprule
Family & How 1{,}001 tokens are added & Token names & Token ids \\
\midrule
\logoG Gemma~4 & Assign reserved vocabulary rows & \texttt{<unused$\{2968+k\}$>}, $k=0,\ldots,1000$ & 258{,}885--259{,}885 \\
\logoQ Qwen3.5 & Append new vocabulary rows & \texttt{<loc0000>}--\texttt{<loc1000>} & 248{,}077--249{,}077 \\
\bottomrule
\end{tabularx}
\caption{Coordinate tokens added to each model family. Columns give how the tokens are added, their names and their ids. Each grid value has one token; existing token ids stay unchanged.}
\label{tab:s-token-recipe}
\end{table}
Answers use each model's usual end-of-turn token, \texttt{<turn|>} for Gemma~4 and \texttt{<|im\_end|>} for Qwen3.5. In Gemma~4 and Qwen3.5-2B the output layer reuses the input embedding, so the new rows serve both. Qwen3.5-9B has a separate output layer, so its new rows are added to both.
Every assigned or added row starts at:
\begin{equation*}
e_k=\bar e_{\rm digit}+\alpha\bigl(\sin(k\,10000^{-2i/d}),\,\cos(k\,10000^{-2i/d})\bigr)_{i=0}^{d/2-1}.
\end{equation*}
Here $\bar e_{\rm digit}$ averages the ten digit-token embeddings, $d$ is the embedding width, and $\alpha$ gives the sinusoid half their mean norm, placing nearby values near one another and the model's digits.

\subsection{The Gaussian training target}\label{sec:s-gauss}
For a coordinate, spread the target over nearby values with $\sigma=2$ as in Eq.~\ref{eq:gauss}. Drop target entries below $10^{-4}$. At coordinate positions, use cross-entropy against the model's full-vocabulary probabilities (Eq.~\ref{eq:loss}); at other answer positions, use one-hot targets, and give prompt tokens no loss. An absent answer is the end token alone, so its first step trains the model to stop.

\subsection{Training settings and compute}\label{sec:s-recipe}\label{sec:s-code}
Stage~1 fine-tunes on pointing examples (Section~\ref{sec:method}); three-epoch runs restart from the released model and reshuffle each epoch. Stage~2 starts from the one-epoch coordinate-token adapter and trains one more epoch on the released model's answers to non-pointing prompts, mixed with about as many pointing examples (Section~\ref{sec:replay}). Released answers use greedy decoding with thinking off; empty answers and those cut at the token limit are dropped.

\begin{table}[H]
\centering\fontsize{8.2}{9.6}\selectfont\setlength{\tabcolsep}{1.8pt}
\sbox{\sSevenBox}{\begin{tabular}{@{}lcccc@{}}
\toprule
 & \logoG E2B & \logoG E4B & \logoQ 2B & \logoQ 9B \\
\midrule
\multicolumn{5}{@{}l}{\textit{Stage 1: pointing fine-tune}} \\
\addlinespace[1pt]
Learning rate & \multicolumn{4}{c}{$10^{-4}$, cosine, 3\% warm-up} \\
LoRA rank / alpha & \multicolumn{4}{c}{32 / 32} \\
Batch & \multicolumn{4}{c}{16} \\
Steps, 1 / 3 epochs & \multicolumn{4}{c}{3{,}124 / 9{,}372} \\
Trained \%, JSON & 0.94 & 0.87 & 1.50 & 0.91 \\
Trained \%, coord. & 0.97 & 0.90 & 1.59 & 1.00 \\
\midrule
\multicolumn{5}{@{}l}{\textit{Stage 2: self-replay}} \\
\addlinespace[1pt]
Starts from & \multicolumn{4}{c}{the coord.\ 1-epoch adapter} \\
Rows & 33{,}216 & -- & 32{,}416 & -- \\
Steps & 2{,}076 & -- & 2{,}026 & -- \\
Learning rate & $5{\times}10^{-5}$ & -- & $5{\times}10^{-5}$ & -- \\
\midrule
\multicolumn{5}{@{}l}{\textit{Shared by both stages}} \\
\addlinespace[1pt]
Revision & {\fontsize{7.6}{8.2}\selectfont\texttt{4adf157}} & {\fontsize{7.6}{8.2}\selectfont\texttt{4ecc2ba}} & {\fontsize{7.6}{8.2}\selectfont\texttt{15852e8}} & {\fontsize{7.6}{8.2}\selectfont\texttt{c202236}} \\
Image tokens & 1{,}120 & 1{,}120 & default & default \\
Data seed & \multicolumn{4}{c}{20261111} \\
Training seed & \multicolumn{4}{c}{20260928} \\
Extra seeds & \multicolumn{4}{c}{1110, 955} \\
transformers, PEFT & \multicolumn{4}{c}{5.17.0, 0.21.0} \\
torch, vLLM & \multicolumn{4}{c}{2.13.0, 0.30.0} \\
Optimizer & \multicolumn{4}{c}{AdamW, $\beta=(0.9,0.999)$} \\
Weight decay & \multicolumn{4}{c}{none} \\
Precision / CUDA & \multicolumn{4}{c}{bfloat16 / 13.0} \\
Forward / step & \multicolumn{4}{c}{1 answer / 16 accumulated answers} \\
Answer loss weight & \multicolumn{4}{c}{$1/\sqrt n$ for $n$ answer tokens} \\
\bottomrule
\end{tabular}}
\sbox{\sEightBox}{\begin{tabular}{@{}lrrrr@{}}
\toprule
Run & Epochs & Examples & H100-h & TFLOP \\
\midrule
\multicolumn{5}{@{}l}{\logoG Gemma~4 E2B} \\
\quad Stage 1, JSON & 1 & 49{,}984 & 7.9 & 716{,}919 \\
\quad Stage 1, coord.\ tokens & 1 & 49{,}984 & 7.8 & 687{,}630 \\
\quad Stage 1, coord.\ tokens & 3 & 149{,}952 & 24.0 & 2{,}062{,}890 \\
\quad Stage 2, self-replay & 1 & 33{,}216 & 5.1 & 433{,}341 \\
\addlinespace[2pt]
\multicolumn{5}{@{}l}{\logoG Gemma~4 E4B} \\
\quad Stage 1, JSON & 1 & 49{,}984 & 9.5 & 1{,}280{,}766 \\
\quad Stage 1, coord.\ tokens & 1 & 49{,}984 & 9.5 & 1{,}221{,}452 \\
\quad Stage 1, coord.\ tokens & 3 & 149{,}952 & 28.6 & 3{,}664{,}355 \\
\addlinespace[2pt]
\multicolumn{5}{@{}l}{\logoQ Qwen3.5-2B} \\
\quad Stage 1, JSON & 1 & 49{,}984 & 9.9 & 350{,}248 \\
\quad Stage 1, coord.\ tokens & 1 & 49{,}984 & 9.7 & 326{,}358 \\
\quad Stage 1, coord.\ tokens & 3 & 149{,}952 & 32.1 & 979{,}074 \\
\quad Stage 2, self-replay & 1 & 32{,}416 & 6.7 & 216{,}007 \\
\addlinespace[2pt]
\multicolumn{5}{@{}l}{\logoQ Qwen3.5-9B} \\
\quad Stage 1, JSON & 1 & 49{,}984 & 13.0 & 1{,}237{,}878 \\
\quad Stage 1, coord.\ tokens & 1 & 49{,}984 & 12.6 & 1{,}137{,}643 \\
\quad Stage 1, coord.\ tokens & 3 & 149{,}952 & 33.6$^{\dagger}$ & 3{,}412{,}928 \\
\midrule
Total, 14 runs & & & 210.0 & 17{,}727{,}487 \\
\bottomrule
\end{tabular}}
\typeout{S7_WIDTH_PT=\the\wd\sSevenBox}
\typeout{S8_WIDTH_PT=\the\wd\sEightBox}
\typeout{S7S8_PAIR_WIDTH_PT=\the\dimexpr\wd\sSevenBox+\wd\sEightBox+6pt\relax}
\begin{minipage}[t]{0.49\linewidth}\vspace{0pt}\centering\usebox{\sSevenBox}
\par\vspace{2pt}
\begin{minipage}{\wd\sSevenBox}\footnotesize\raggedright
E2B/E4B: Gemma~4; 2B/9B: Qwen3.5; coord.: coordinate tokens; trained: share of weights trained. Revision: first seven checkpoint characters.
\end{minipage}
\captionof{table}{Training settings for the pointing and self-replay stages, one column per model.}\label{tab:s-settings}
\end{minipage}\hfill
\begin{minipage}[t]{0.49\linewidth}\vspace{0pt}\centering\usebox{\sEightBox}
\par\vspace{2pt}
\begin{minipage}{\wd\sEightBox}\footnotesize\raggedright
H100-h: H100 GPU hours; coord.: coordinate tokens. $^{\dagger}$Two H100s for 16.8 hours. One epoch on one H100 takes 12.6 hours, so three would take about 38 hours under the same conditions.
\end{minipage}
\captionof{table}{Compute used by 14 training runs, totaling 210.0 H100 hours. Examples count training examples seen across all epochs. TFLOP are estimated from token counts and model sizes.}\label{tab:s-compute}
\end{minipage}
\end{table}

We estimate training compute with the usual rule of about six operations per parameter per token~\cite{kaplan2020scaling}, adjusted for LoRA. The frozen language-model weights cost four per token (the forward pass and the backward pass through them), the LoRA weights six, and the frozen vision encoder two per image patch (forward only). Token counts come from the training logs and include prompt, image and answer tokens.

The pointing set is split 90/10 into 49{,}990 training and 5{,}555 validation rows. Validation tracks loss on 200 examples every 250 steps, and each fine-tune uses its final adapter.

\FloatBarrier

\subsection{Our decoding scheme on real answers}\label{sec:s-stoprule}
Figures~\ref{fig:s-stoprule} and~\ref{fig:s-better} show three-epoch coordinate-token fine-tunes on real answers. Each coordinate token is one cell of the 0--1000 grid. We keep the first point/no-point decision greedy. For later points, the end token must exceed 40\% of the probability assigned to end plus all coordinate cells, $\tau=0.4$ (Eq.~\ref{eq:tau}); Gaussian smoothing with $\sigma=2$ selects the cells.

\noindent\begin{minipage}{\linewidth}
\centering
\includegraphics[width=0.93\linewidth]{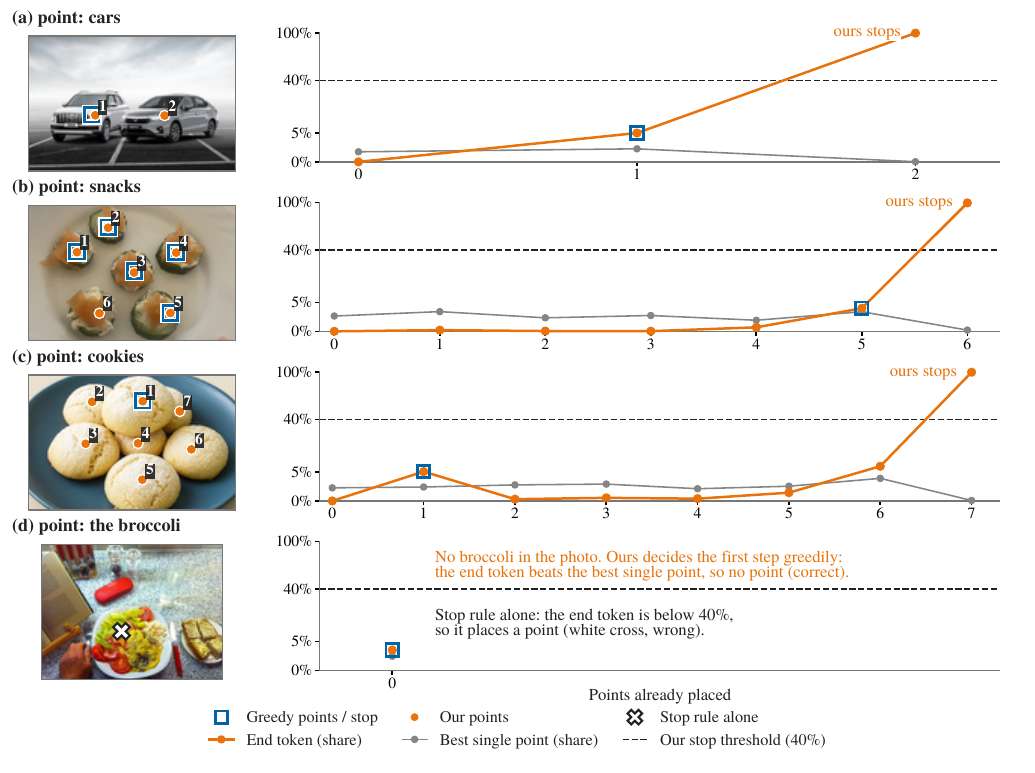}
\captionof{figure}{When greedy decoding and our scheme stop, on four requests. Each row shows the photograph with greedy's points (blue squares) and ours (numbered orange dots), and, at each decision along our answer, the end token's share (orange) and the best single point's share (grey) of the probability on end plus all cells, on a square-root axis. On the plots, the blue square marks where greedy stops and the dashed line our 40\% threshold; the white cross is the point the stop rule alone would place. Three-epoch Qwen3.5-2B (a, b, d) and Qwen3.5-9B (c) fine-tunes.}
\label{fig:s-stoprule}
\vspace{2pt}
\includegraphics[width=0.88\linewidth]{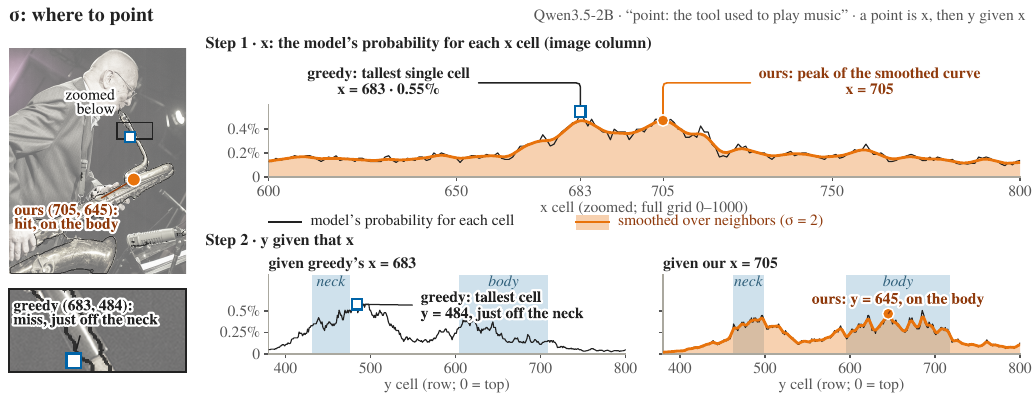}
\captionof{figure}{How greedy decoding and our scheme choose one point for ``point: the tool used to play music''. Left: the photograph with greedy's point (blue square) and ours (orange circle), and a zoom on greedy's point. Top: the probability of each $x$ cell (black) and its Gaussian smoothing with $\sigma=2$ (orange). Bottom: the probability of each $y$ cell given greedy's $x$ (left) and given our $x$ (right); blue bands mark rows on the saxophone. Three-epoch Qwen3.5-2B fine-tune.}
\label{fig:s-better}
\end{minipage}

After one car, five snacks, and one cookie, greedy stops, while our scheme continues to two, six, and seven points. Smoothing moves the saxophone point from $x=683$ to $x=705$. The distribution acts differently for the first point. Therefore, we keep the first decision greedy so that an absent target gets no point. The last photo without broccoli demonstrates this, the end token beats every single point but stays below 40\%, so the stop rule alone would point at the salad. Across four three-epoch fine-tunes on PointArena, our scheme makes 201 answers right that greedy gets wrong and 84 wrong that greedy gets right. Of the 247 gains on PointArena and PixMo-Points, 167 come from the stop rule continuing, 78 from smoothing moving a point, and 2 from other changes.
\FloatBarrier

\section{How we measured}\label{sec:s-measure}

\subsection{Prompts and released answer forms}\label{sec:s-prompts}
Neither Gemma~4 nor Qwen3.5 publishes a pointing prompt for its released model, so each released model is asked with the closest prompt its developers publish (Table~\ref{tab:s-prompts}). Our fine-tunes are asked with the one prompt they were trained on. Figure~\ref{fig:coins} instead gives all four models our prompt, so that only the answer form differs. Every request uses the model's own chat template with thinking off and the photograph before the text. We use no system message, except for Rex-Omni, which uses its own. Answers stop at 1{,}024 tokens.

\begin{table}[H]
\centering\small\setlength{\tabcolsep}{4pt}\renewcommand{\arraystretch}{1.12}
\newsavebox{\sPromptBox}
\sbox{\sPromptBox}{\begin{tabular}{@{}>{\raggedright\arraybackslash}p{0.20\linewidth}>{\raggedright\arraybackslash}p{0.56\linewidth}>{\raggedright\arraybackslash}p{0.17\linewidth}@{}}
\toprule
Model & Point and box requests & Source \\
\midrule
\logoG Gemma~4, released & \textbf{Point}\enspace\texttt{Point to <target> in the image.\newline The answer should follow the json format: [\{"point": <point>\}, ...].\newline The points are in [y, x] format normalized to 0-1000.}\par\smallskip\textbf{Box}\enspace\texttt{detect <phrase>} & Gemini Robotics-ER docs~\cite{gemini_robotics_er_docs} (point); Gemma~4 image guide~\cite{gemma4_image_docs} (box) \\
\addlinespace[5pt]
\logoQ Qwen3.5, released & \textbf{Point}\enspace\texttt{Locate <target> in this image. Output the point coordinates in JSON format.}\par\smallskip\textbf{Box}\enspace\texttt{Locate <phrase>, output its bbox coordinates using JSON format.} & Qwen3-VL cookbook~\cite{qwen3vl_cookbook} \\
\addlinespace[5pt]
Our fine-tunes & \textbf{Point}\enspace\texttt{point: <target>}\par\smallskip\textbf{Box}\enspace the Gemma~4 or Qwen3.5 box prompt above & this work \\
\addlinespace[5pt]
Rex-Omni & \textbf{Point}\enspace \textbf{System:} \texttt{You are a helpful assistant}\par\textbf{User:} \texttt{Point to <target>.}\par\smallskip\textbf{Box}\enspace\texttt{Detect <phrase>. Output the bounding box coordinates in [x0, y0, x1, y1] format.} & its code~\cite{jiang2026rexomni} \\
\addlinespace[5pt]
LocateAnything-3B & \textbf{Point}\enspace\texttt{Point to: <target>.}\par\smallskip\textbf{Box}\enspace\texttt{Locate a single instance that matches the following description: <phrase>.} & its code~\cite{wang2026locateanything} \\
\addlinespace[5pt]
\logoM Moondream 3.1 & \textbf{Point}\enspace \texttt{point(image, target)}\par\smallskip\textbf{Box}\enspace \texttt{detect(image, target)} & its docs~\cite{moondream_docs} \\
\bottomrule
\end{tabular}}\typeout{PROMPT_WIDTH_PT=\the\wd\sPromptBox}\usebox{\sPromptBox}
\caption{One row per model or family, with where its prompts are published. \texttt{<target>} is the item's target phrase (Section~\ref{sec:s-evalsets}); \texttt{<phrase>}, the object a box request names. These prompts give the Released rows of Table~\ref{tab:pr} and the Base rows of Table~\ref{tab:speed}.}
\label{tab:s-prompts}
\end{table}
Released models keep their trained answer habits: Qwen3.5 often keeps a \texttt{json} fence and label even under a bare-list prompt. Table~\ref{tab:s-forms} compares complete one-point answers to the same PointArena request under three answer-form prompts. Its $a$ per point and $b$ per answer come from 982 PointArena items, separate from the timing photographs. The wrappers change cost, while each coordinate digit still costs a token (Sections~\ref{sec:related} and~\ref{sec:results}). A decoder can force a shorter form, but does not remove the digit tokens.

\begin{table}[H]
\centering\frenchspacing\setlength{\tabcolsep}{3pt}
\sbox{\sFiveBox}{\begin{tabularx}{\linewidth}{@{}p{0.11\linewidth}>{\raggedright\arraybackslash}X>{\raggedright\arraybackslash}X@{}}
\toprule
Answer form & \logoG Gemma~4 E2B & \logoQ Qwen3.5-2B \\
\midrule
JSON with label & {\scriptsize \tkf{[}\tk{\char123{}"}\tk{point}\tk{":}\tk{\tsp{}[}\tkd{5}\tkd{8}\tkd{3}\tk{,}\tk{\tsp{}}\tkd{5}\tkd{5}\tkd{0}\tk{],}\tk{\tsp{}"}\tk{label}\tk{":}\tk{\tsp{}"}\tk{fore}\tk{most}\tk{\tsp{}tree}\tk{"}\tkf{\char125{}]}\tkf{<turn|>}\par\smallskip\textbf{24 tokens}; $a=20.8,\ b=2.4$} & {\scriptsize \tkf{\btk}\tkf{json}\tk{\tnl}\tk{[}\tk{\tnl}\tk{\tabk}\tk{\char123{}"}\tk{point}\tk{\_}\tk{2}\tk{d}\tk{":}\tk{\tsp{}[}\tkd{5}\tkd{9}\tkd{0}\tk{,}\tk{\tsp{}}\tkd{6}\tkd{0}\tkd{0}\tk{],}\tk{\tsp{}"}\tk{label}\tk{":}\tk{\tsp{}"}\tk{fore}\tk{most}\tk{\tsp{}tree}\tk{"\char125{}}\tk{\tnl}\tk{]}\tk{\tnl}\tkf{\btk}\tkf{<|im\_end|>}\par\smallskip\textbf{35 tokens}; $a=24.2,\ b=11.0$} \\
\addlinespace[4pt]
JSON & {\scriptsize \tkf{[}\tk{\tnl}\tk{\tsp{}\tsp{}}\tk{\char123{}"}\tk{y}\tk{":}\tk{\tsp{}}\tkd{4}\tkd{7}\tkd{0}\tk{,}\tk{\tsp{}"}\tk{x}\tk{":}\tk{\tsp{}}\tkd{5}\tkd{3}\tkd{0}\tk{\char125{}}\tk{\tnl}\tkf{]}\tkf{<turn|>}\par\smallskip\textbf{22 tokens}; $a=16.3,\ b=4.8$} & {\scriptsize \tkf{\btk}\tkf{json}\tk{\tnl}\tk{[}\tk{\tnl}\tk{\tabk}\tk{\char123{}"}\tk{y}\tk{":}\tk{\tsp{}}\tkd{7}\tkd{1}\tkd{0}\tk{,}\tk{\tsp{}"}\tk{x}\tk{":}\tk{\tsp{}}\tkd{4}\tkd{2}\tkd{0}\tk{\char125{}}\tk{\tnl}\tk{]}\tk{\tnl}\tkf{\btk}\tkf{<|im\_end|>}\par\smallskip\textbf{27 tokens}; $a=18.0,\ b=11.1$} \\
\addlinespace[4pt]
Bare list & {\scriptsize \tkf{[[}\tkd{5}\tkd{1}\tkd{8}\tk{,}\tkd{5}\tkd{4}\tkd{0}\tkf{]]}\tkf{<turn|>}\par\smallskip\textbf{10 tokens}; $a=8.2,\ b=1.1$} & {\scriptsize \tkf{\btk}\tkf{json}\tk{\tnl}\tk{[[}\tkd{5}\tkd{6}\tkd{0}\tk{,}\tk{\tsp{}}\tkd{4}\tkd{2}\tkd{0}\tk{]]}\tk{\tnl}\tkf{\btk}\tkf{<|im\_end|>}\par\smallskip\textbf{16 tokens}; $a=9.8,\ b=5.9$} \\
\bottomrule
\end{tabularx}}\typeout{S5_WIDTH_PT=\the\wd\sFiveBox}\usebox{\sFiveBox}
\caption{Complete one-point answers to the same PointArena request, ``Point to the foremost tree.'' Blue boxes are coordinate-digit tokens; yellow boxes mark wrappers, code fences, and end tokens. Counts include the end token. For $N$ points, $aN+b$ is fitted on released answers in each requested form over 982 items. The Qwen3.5-2B bare-list fit uses only 40 answers that were bare lists.}
\label{tab:s-forms}
\end{table}

\noindent\textbf{Reading the answers.}
\begin{itemize}
\item \emph{Coordinate-token fine-tunes.} An answer must consist of coordinate tokens and the end token only; the tokens are read in pairs, $x$ then $y$. Anything else is unreadable.
\item \emph{JSON fine-tunes.} An answer must parse as a JSON list of \texttt{\{"point": [x, y]\}} items with values from 0 to 1000; a code fence around it is allowed. \texttt{[]} means nothing is there. Anything else is unreadable.
\item \emph{Released models.} Each family's own JSON is read in its own axis order ($y$ first for Gemma~4). On COCO absent, an empty list counts as ``nothing there'', and so does a plain-language refusal that contains no coordinates (a word such as ``no'', ``none'', ``cannot'' or ``absent'').
\end{itemize}
An unreadable answer, or one that reaches the token limit, counts as wrong, and for precision as an answer that gives a point.

\subsection{Scoring and significance tests}\label{sec:s-scoring}
Table~\ref{tab:s-evaltab} gives the rule for each evaluation set and general skill.

\noindent\textbf{F1 for pointing} (Table~\ref{tab:pr}) combines PointArena and COCO absent. Recall is PointArena accuracy. Among answers that give a point, precision is the share that are right; wrong PointArena points and points given for absent objects lower it. For example, the Gemma~4 E2B JSON fine-tune gets 485 of 782 PointArena items right (62.0\% recall). It gives a wrong point on 295 PointArena items and a point on 49 of 500 COCO absent items. Its precision is $485/(485+295+49)=58.5\%$, and $F_1=60.2$.

\noindent\textbf{Significance.} For the epoch comparison (Section~\ref{sec:results}), we use an exact McNemar test on paired right/wrong results, with a Holm correction over the four models. For each general skill, we bootstrap the paired difference from the released model with 10{,}000 item resamples (seed 0). A 95\% interval below zero marks a lost skill (Section~\ref{sec:retention}).

\subsection{How speed was measured}\label{sec:s-speed}
We time one request at a time on one H100 80\,GB, with no other job on the machine. Gemma~4 and Qwen3.5 run on vLLM 0.30.0 with the accuracy-run settings. We set Gemma~4\textquotesingle s maximum soft image tokens (\texttt{max\_soft\_tokens}) to 1{,}120. Moondream~3.1 runs its point skill in its own engine, Photon (Kestrel 0.7.0), in process, with a BF16 key-value cache.

Every model receives the same 40 photographs from COCO val2017 and PointArena, with 1 to 21 targets each. The photographs are letterboxed to $1024\times768$ pixels and saved as identical JPEG bytes. We ask each photograph 3 times in 3 fixed shuffled orders after 4 untimed warm-up requests: 120 timed requests per model. Prefix and image caches are off. Released models get the prompts of Table~\ref{tab:s-prompts}; our fine-tunes get \texttt{point: <target>} and decode greedily.

The same prompt on the same photograph can produce a different number of points on each run, so runs cannot be matched by exact answer length. We time each request from sending it to its last token. We read each answer and count its points; unreadable answers and answers cut at the token limit are left out. A straight line fitted to request time against the point count gives the reported 1-point and 16-point times.

\begingroup\emergencystretch=3em For vLLM, we take the per-request differences in the \texttt{vllm:request\_\allowbreak prefill\_\allowbreak time\_\allowbreak seconds} and \texttt{vllm:request\_\allowbreak decode\_\allowbreak time\_\allowbreak seconds} histogram sums; their count increments identify each request. We also read \texttt{vllm:e2e\_\allowbreak request\_\allowbreak latency\_\allowbreak seconds}, \texttt{vllm:request\_\allowbreak queue\_\allowbreak time\_\allowbreak seconds}, and \texttt{vllm:time\_\allowbreak to\_\allowbreak first\_\allowbreak token\_\allowbreak seconds} to separate the remaining time, and \texttt{vllm:inter\_\allowbreak token\_\allowbreak latency\_\allowbreak seconds} to cross-check decode time per token~\cite{vllm_metrics_docs}. Kestrel provides prefill, first-token, and decode times for Moondream~3.1. The remaining time includes request handling, image resizing, and tokenization.\par\endgroup

\begin{figure}[H]
\noindent\begin{minipage}[t]{0.48\linewidth}\vspace{0pt}\centering
\includegraphics[width=\linewidth]{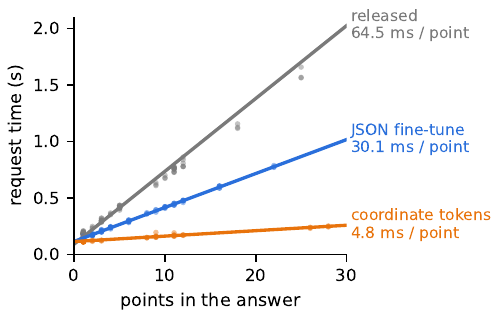}
\captionof{figure}{Qwen3.5-2B request time against answer length. Dots are requests; lines fit time per answer form. The horizontal axis ends at 30 points.}\label{fig:s-speed}
\end{minipage}\hfill
\begin{minipage}[t]{0.49\linewidth}\vspace{0pt}\centering\fontsize{7.4}{8.3}\selectfont\setlength{\tabcolsep}{2pt}
\begin{tabular}{@{}llrrrr@{}}
\toprule
Model & Answer & Pre. & Prefill & Decode & Total \\
\midrule
\logoG Gemma~4 E2B & Released & 83 & 128 & 1{,}515 & 1{,}726 \\
 & JSON & 79 & 128 & 927 & 1{,}134 \\
 & Coord. & 85 & 127 & 138 & 349 \\
\logoQ Qwen3.5-2B & Released & 63 & 46 & 1{,}013 & 1{,}123 \\
 & JSON & 63 & 46 & 486 & 596 \\
 & Coord. & 62 & 52 & 76 & 190 \\
\logoG Gemma~4 E4B & Released & 82 & 131 & 2{,}410 & 2{,}622 \\
 & JSON & 84 & 131 & 1{,}387 & 1{,}603 \\
 & Coord. & 80 & 134 & 209 & 424 \\
\logoQ Qwen3.5-9B & Released & 66 & 65 & 2{,}793 & 2{,}924 \\
 & JSON & 65 & 62 & 1{,}439 & 1{,}566 \\
 & Coord. & 64 & 64 & 221 & 349 \\
\bottomrule
\end{tabular}
\captionof{table}{A 16-point request in ms on one H100: preprocessing (Pre.), prefill and decode from fitted lines; Coord.: coordinate tokens.}\label{tab:s-16pt}
\end{minipage}
\end{figure}

\noindent Figure~\ref{fig:s-speed} shows the time of each Qwen3.5-2B request against the number of points in its answer, on the 40 timing photographs. Each added point costs 64.5\,ms in the released answer form, 30.1\,ms in our JSON and 4.8\,ms with coordinate tokens. Table~\ref{tab:s-16pt} splits a 16-point request the same way Table~\ref{tab:speed} splits a 1-point request. With coordinate tokens, decoding no longer dominates a 16-point request for Gemma~4 E2B and Qwen3.5-2B: it falls from 1{,}515 to 138\,ms and from 1{,}013 to 76\,ms, and from 88\% and 90\% of the request to 39\% and 40\%. It takes 49\% for Gemma~4 E4B and 63\% for Qwen3.5-9B. Moondream~3.1 (the configuration of Table~\ref{tab:speed}) takes 138\,ms for a 16-point request, from Kestrel's metrics: 21\,ms of preprocessing, 37\,ms of prefill and 80\,ms of decoding (58\%).

\clearpage
\section{Results the main \texorpdfstring{text}{text} refers to}\label{sec:s-promised}

\subsection{Released models, answer formats, rows and epochs}\label{sec:s-prf}\label{sec:s-fig2}
Section~\ref{sec:results} shows the fine-tunes' precision gains; Table~\ref{tab:s-prf} gives their precision, recall and F1, and the exact PointArena values behind Figure~\ref{fig:dataeff}, including the extra model and epoch runs promised in its caption.
Section~\ref{sec:results} also states that for Qwen3.5 more data helps more than more epochs: Qwen3.5-2B reaches 71.5\% after one epoch over 100{,}000 rows against 70.1\% after three epochs over 49{,}990, with fewer examples seen, while Gemma~4 E2B gains from both (60.9\% and 64.3\%).

\begin{table}[H]
\centering\small\setlength{\tabcolsep}{3.4pt}
\newsavebox{\fxTabletabsprf}
\sbox{\fxTabletabsprf}{\begin{tabular}{@{}llrrrrr@{}}
\toprule
Model & Answer & Rows & Ep. & Recall & Precision & F1 \\
\midrule
\logoG Gemma~4 E2B & Released & -- & -- & 45.9 & 28.5 & 35.2 \\
 & JSON & 49{,}990 & 1 & 62.0 & 58.5 & 60.2 \\
 & Coord. & 49{,}990 & 1 & 54.7 & 58.2 & 56.4 \\
 & Coord. & 49{,}990 & 2 & 60.5 & 58.0 & 59.2 \\
 & Coord. & 49{,}990 & 3 & 64.3 & 62.2 & 63.2 \\
 & Coord. & 75{,}000 & 1 & 57.8 & 58.4 & 58.1 \\
 & Coord. & 100{,}000 & 1 & 60.9 & 59.9 & 60.4 \\
\addlinespace[2pt]
\logoG Gemma~4 E4B & Released & -- & -- & 59.2 & 45.5 & 51.4 \\
 & JSON & 49{,}990 & 1 & 71.9 & 66.9 & 69.3 \\
 & Coord. & 49{,}990 & 1 & 61.3 & 59.7 & 60.4 \\
 & Coord. & 49{,}990 & 2 & 70.5 & 68.4 & 69.4 \\
 & Coord. & 49{,}990 & 3 & 71.2 & 67.4 & 69.2 \\
\addlinespace[2pt]
\logoQ Qwen3.5-2B & Released & -- & -- & 57.2 & 56.8 & 57.0 \\
 & JSON & 4{,}999 & 1 & 68.8 & 66.2 & 67.5 \\
 & JSON & 14{,}997 & 1 & 70.8 & 64.5 & 67.5 \\
 & JSON & 49{,}990 & 1 & 71.0 & 67.6 & 69.2 \\
 & Coord. & 4{,}999 & 1 & 19.3 & 21.3 & 20.2 \\
 & Coord. & 14{,}997 & 1 & 54.5 & 52.5 & 53.5 \\
 & Coord. & 14{,}997 & 2 & 64.7 & 63.1 & 63.9 \\
 & Coord. & 49{,}990 & 1 & 68.0 & 67.3 & 67.7 \\
 & Coord. & 49{,}990 & 2 & 69.4 & 68.0 & 68.7 \\
 & Coord. & 49{,}990 & 3 & 70.1 & 69.0 & 69.5 \\
 & Coord. & 100{,}000 & 1 & 71.5 & 67.8 & 69.6 \\
\addlinespace[2pt]
\logoQ Qwen3.5-9B & Released & -- & -- & 74.4 & 59.3 & 66.0 \\
 & JSON & 49{,}990 & 1 & 80.2 & 73.8 & 76.8 \\
 & Coord. & 49{,}990 & 1 & 78.4 & 74.8 & 76.6 \\
 & Coord. & 49{,}990 & 2 & 79.5 & 75.6 & 77.5 \\
 & Coord. & 49{,}990 & 3 & 78.9 & 75.2 & 77.0 \\
\bottomrule
\end{tabular}}
\begin{minipage}{\wd\fxTabletabsprf}
\usebox{\fxTabletabsprf}
\par\vspace{3pt}
{\footnotesize\raggedright Ep.: epochs; Coord.: coordinate tokens with our decoding scheme; JSON: greedy. Rows $\times$ epochs gives examples seen. -- in Rows and Ep.: no fine-tuning. \par}
\end{minipage}
\caption{Recall, precision and F1 across models, answer formats and training budgets. Recall is PointArena accuracy; precision is the share of correct PointArena answers among answers giving a point on PointArena and the 500 COCO absent photographs; F1 is their harmonic mean. Scores are percentages (higher is better).}
\label{tab:s-prf}\label{tab:s-fig2}
\end{table}

\clearpage
\subsection{Precision, recall and F1 at other stop thresholds}\label{sec:s-tau}\label{sec:s-greedy}
Section~\ref{sec:decodescheme} states our decoding rule; Table~\ref{tab:s-tau} gives other stop thresholds, plain greedy decoding and the stop rule alone, without retraining.

\begin{table}[H]
\centering\footnotesize\renewcommand{\arraystretch}{0.9}\setlength{\tabcolsep}{3.5pt}
\newsavebox{\fxTabletabstau}
\sbox{\fxTabletabstau}{\begin{tabular}{@{}ll*{16}{r}@{}}
\toprule
& & \multicolumn{4}{c}{\logoG Gemma~4 E2B} & \multicolumn{4}{c}{\logoG Gemma~4 E4B} & \multicolumn{4}{c}{\logoQ Qwen3.5-2B} & \multicolumn{4}{c}{\logoQ Qwen3.5-9B} \\
\cmidrule(lr){3-6}\cmidrule(lr){7-10}\cmidrule(lr){11-14}\cmidrule(l){15-18}
Decoding & $\tau$ & Prec. & Rec. & F1 & Abs. & Prec. & Rec. & F1 & Abs. & Prec. & Rec. & F1 & Abs. & Prec. & Rec. & F1 & Abs. \\
\midrule
Greedy &  & 49.7 & 46.9 & 48.3 & 96.2 & 50.4 & 51.9 & 51.2 & 94.0 & 61.0 & 61.5 & 61.3 & 97.6 & 69.7 & 73.0 & 71.3 & 92.4 \\
\addlinespace[2pt]
Stop rule alone & 0.3 & 51.9 & 56.9 & 54.3 & 83.6 & 54.9 & 60.1 & 57.4 & 84.8 & 65.4 & 67.3 & 66.3 & 95.2 & 71.1 & 77.6 & 74.2 & 85.4 \\
 & 0.4 & 50.3 & 56.0 & 53.0 & 81.0 & 53.5 & 59.5 & 56.3 & 82.2 & 65.3 & 67.6 & 66.5 & 94.2 & 71.4 & 78.4 & 74.7 & 84.4 \\
 & 0.5 & 49.0 & 55.1 & 51.9 & 78.6 & 53.0 & 59.3 & 56.0 & 80.8 & 63.6 & 66.2 & 64.9 & 93.6 & 70.9 & 78.5 & 74.5 & 83.2 \\
 & 0.8 & 41.1 & 49.0 & 44.7 & 69.4 & 45.6 & 52.2 & 48.7 & 73.2 & 57.2 & 61.4 & 59.2 & 88.6 & 64.5 & 75.3 & 69.5 & 73.8 \\
 & 0.95 & 26.2 & 34.0 & 29.6 & 53.6 & 29.6 & 37.1 & 32.9 & 59.2 & 39.0 & 43.4 & 41.1 & 82.0 & 44.0 & 55.8 & 49.2 & 58.4 \\
\addlinespace[2pt]
Our rule & 0.1 & 57.6 & 54.3 & 55.9 & 96.4 & 59.2 & 61.1 & 60.1 & 94.0 & 67.2 & 68.0 & 67.6 & 97.4 & 74.1 & 77.6 & 75.8 & 92.4 \\
 & 0.2 & 58.2 & 55.0 & 56.5 & 96.2 & 61.4 & 63.0 & 62.2 & 94.0 & 67.0 & 67.6 & 67.3 & 97.6 & 74.4 & 77.9 & 76.1 & 92.4 \\
 & 0.3 & 57.3 & 54.0 & 55.6 & 96.4 & 59.4 & 61.3 & 60.3 & 94.0 & 67.0 & 67.8 & 67.4 & 97.6 & 74.6 & 78.1 & 76.3 & 92.4 \\
 & 0.4 & 58.2 & 54.7 & 56.4 & 96.2 & 59.7 & 61.3 & 60.4 & 94.0 & 67.3 & 68.0 & 67.7 & 97.6 & 74.8 & 78.4 & 76.6 & 92.4 \\
 & 0.6 & 57.0 & 53.3 & 55.1 & 96.2 & 58.0 & 58.7 & 58.3 & 94.2 & 65.2 & 66.0 & 65.6 & 97.6 & 74.5 & 78.0 & 76.2 & 92.4 \\
 & 0.8 & 49.7 & 46.7 & 48.2 & 96.2 & 53.7 & 53.5 & 53.6 & 94.2 & 61.5 & 62.3 & 61.9 & 97.4 & 72.0 & 75.4 & 73.7 & 92.4 \\
\bottomrule
\end{tabular}}
\begin{minipage}{\wd\fxTabletabstau}
\usebox{\fxTabletabstau}
\par\vspace{3pt}
{\footnotesize\raggedright Prec.: precision, the share of given points that are right; Rec.: recall (PointArena accuracy); Abs.: COCO absent photographs answered with no point. Our rule applies Gaussian smoothing and makes the first decision greedily before applying the stop rule. The stop rule alone applies from the first step, without smoothing.\par}
\end{minipage}
\caption{Stop-rule thresholds for the one-epoch coordinate-token fine-tunes. Precision, recall, F1 and absent-object accuracy are percentages (higher is better). The paper uses $\tau=0.4$.}
\label{tab:s-tau}
\end{table}

\noindent At $\tau=0.4$, our rule raises precision and PointArena recall over greedy decoding for every model, while absent-object accuracy ties. The greedy coordinate-token recall is from 7.2 to 20.0 percentage points below that of the JSON fine-tunes (Table~\ref{tab:s-prf}), supporting the decoding choice in Section~\ref{sec:results}.

\subsection{Saying ``nothing there'' for a missing object}\label{sec:s-samephoto}
Section~\ref{sec:results} shows that fine-tunes abstain when the target is absent; Table~\ref{tab:s-samephoto} compares released models and one-epoch fine-tunes on the same no-point and end-token measures.

\begin{table}[H]
\centering\footnotesize\renewcommand{\arraystretch}{0.9}\setlength{\tabcolsep}{4pt}
\newsavebox{\fxTabletabssamephoto}
\sbox{\fxTabletabssamephoto}{\begin{tabular*}{\textwidth}{@{\extracolsep{\fill}}llrrr@{}}
\toprule
& & & \multicolumn{2}{c}{Higher end-token probability} \\
\cmidrule(l){4-5}
Model & Answer & No point given & Random absent & Hard absent \\
\midrule
\logoG Gemma~4 E2B & Released & 4.4 & 90.8 & 91.4 \\
 & JSON & 90.2 & 95.6 & 92.8 \\
 & Coord. & 96.2 & 96.0 & 91.8 \\
\addlinespace[2pt]
\logoG Gemma~4 E4B & Released & 51.0 & 72.8 & 64.8 \\
 & JSON & 87.6 & 97.4 & 94.2 \\
 & Coord. & 94.0 & 95.6 & 92.0 \\
\addlinespace[2pt]
\logoQ Qwen3.5-2B & Released & 88.2 & 69.6 & 53.2 \\
 & JSON & 91.6 & 96.8 & 93.4 \\
 & Coord. & 97.6 & 97.2 & 93.8 \\
\addlinespace[2pt]
\logoQ Qwen3.5-9B & Released & 59.6 & 85.2 & 74.5 \\
 & JSON & 86.2 & 96.4 & 94.4 \\
 & Coord. & 92.4 & 96.8 & 93.8 \\
\bottomrule
\end{tabular*}}
\begin{minipage}{\wd\fxTabletabssamephoto}
\usebox{\fxTabletabssamephoto}
\par\vspace{3pt}
{\footnotesize\raggedright No point given: COCO absent scores from Table~\ref{tab:pr}. JSON and Coord. (coordinate tokens) are one-epoch fine-tunes. Random absent: the photograph's random absent category; Hard absent: the absent category that co-occurs most with its present categories, used for at most 30 photographs each.\par}
\end{minipage}
\caption{Abstaining and recognizing absent objects on 500 COCO photographs. No point given is the share of absent questions answered with no point. The end-token columns give the share for which an absent question has higher first-step end-token probability than a present question on the same photograph (50\% is chance). All scores are percentages.}
\label{tab:s-samephoto}
\end{table}

\subsection{Extra seeds, and one epoch against three}\label{sec:s-epochs}
Section~\ref{sec:impl} states that two more seeds per fine-tune land within 2.4 percentage points of the main run, and Section~\ref{sec:results} that three epochs beat one for both Gemma~4 models; Table~\ref{tab:s-seeds} gives the runs and paired tests.
Three coordinate-token epochs significantly raise Gemma~4 E2B from 54.7\% to 64.3\% and E4B from 61.3\% to 71.2\% ($p<0.001$ each). Qwen3.5-2B rises from 68.0\% to 70.1\% ($p=0.38$) and Qwen3.5-9B from 78.4\% to 78.9\% ($p=0.73$), neither a significant gain. Validation loss agrees: on the 200 validation examples (Section~\ref{sec:s-recipe}), the three-epoch coordinate-token runs end below the one-epoch runs by 0.70 (Gemma~4 E4B), 0.37 (E2B), 0.24 (Qwen3.5-2B) and 0.22 (Qwen3.5-9B).

\begin{table}[H]
\centering\small\setlength{\tabcolsep}{4pt}
\newsavebox{\fxTabletabsseeds}
\sbox{\fxTabletabsseeds}{\begin{tabular}{@{}lrrrrrrrcc@{}}
\toprule
& \multicolumn{3}{c}{JSON, 1 ep.} & \multicolumn{3}{c}{Coord., 1 ep.} & Coord. & \multicolumn{2}{c}{$p$} \\
\cmidrule(lr){2-4}\cmidrule(lr){5-7}\cmidrule(l){9-10}
Model & Main & 1110 & 955 & Main & 1110 & 955 & 3 ep. & 1 vs 3 ep. & 3 ep. vs JSON \\
\midrule
\logoG Gemma~4 E2B & 62.0 & 61.1 & 61.5 & 54.7 & 52.9 & 55.6 & 64.3 & $<$0.001 & 0.44 \\
\logoG Gemma~4 E4B & 71.9 & 70.7 & 70.5 & 61.3 & 61.5 & 63.7 & 71.2 & $<$0.001 & 1.00 \\
\logoQ Qwen3.5-2B & 71.0 & 72.8 & 71.7 & 68.0 & 67.6 & 67.3 & 70.1 & 0.38 & 1.00 \\
\logoQ Qwen3.5-9B & 80.2 & 79.8 & 80.4 & 78.4 & 77.2 & 78.4 & 78.9 & 0.73 & 1.00 \\
\bottomrule
\end{tabular}}
\begin{minipage}{\wd\fxTabletabsseeds}
\usebox{\fxTabletabsseeds}
\par\vspace{3pt}
{\footnotesize\raggedright Ep.: epochs; Coord.: coordinate tokens with our decoding scheme; JSON: greedy. Main: runs of Table~\ref{tab:pr}; 1110 and 955: the two additional seeds. The 2.4 percentage-point maximum seed gap is measured, not tested for significance. $p$: exact McNemar tests on 782 items, Holm-corrected over the four models. 1 vs 3 ep.: coordinate tokens after one and three epochs; 3 ep. vs JSON: three coordinate-token epochs against one JSON epoch.\par}
\end{minipage}
\caption{Extra seeds and longer coordinate-token training. PointArena accuracy (\%) and corrected paired-test $p$-values for the fine-tunes.}
\label{tab:s-seeds}\label{tab:s-epochs}
\end{table}

\subsection{General skills of the JSON fine-tunes and larger models}\label{sec:s-table5}
Section~\ref{sec:retention} shows the pointing-only fine-tunes' loss of general skills; Table~\ref{tab:s-t5} gives the JSON fine-tunes and larger-model rows promised there and in Table~\ref{tab:capability}.
All coordinate-token fine-tunes and three of the four JSON fine-tunes trained without self-replay lose average general skills; the exception is Qwen3.5-9B with JSON, whose average rises from 82.6 to 84.1. This can be attributed to captions: 16.6 words on average before fine-tuning, 11.1 after.
Self-replay restores most general skills for Gemma~4 E2B and Qwen3.5-2B (Section~\ref{sec:retention} and Table~\ref{tab:capability}), raising their averages from 37.7 to 69.9 and from 2.4 to 66.5, respectively.

\begin{table}[H]
\centering\small\setlength{\tabcolsep}{10pt}\renewcommand{\arraystretch}{0.9}
\newsavebox{\fxTabletabst}
\sbox{\fxTabletabst}{\begin{tabular}{@{}lrrrrrrrrr@{}}
\toprule
Model & Point & Det. & Qu. & Text & Capt. & Math & Ins. & Tools & Avg. \\
\midrule
\rowcolor{capRefGrey}\logoG Gemma~4 E2B & 45.9 & 21.4 & 51.0 & 70.5 & 41.3 & 91.2 & 80.6 & 87.9 & 70.4 \\
\quad JSON & 62.0 & 0.0 & 41.7 & 69.6 & 37.8 & 90.7 & 78.4 & 78.3 & 66.1 \\
\rowcolor{capRefGrey}\logoQ Qwen3.5-2B & 57.2 & 85.5 & 67.7 & 78.4 & 49.1 & 78.8 & 67.1 & 74.0 & 69.2 \\
\quad JSON & 71.0 & 36.0 & 0.8 & 0.0 & 0.0 & 70.3 & 46.2 & 28.5 & 24.3 \\
\rowcolor{capRefGrey}\logoG Gemma~4 E4B & 59.2 & 35.9 & 61.5 & 69.1 & 41.1 & 93.1 & 85.2 & 90.9 & 73.5 \\
\quad JSON & 71.9 & 0.0 & 56.3 & 56.0 & 36.1 & 93.1 & 83.4 & 86.3 & 68.5 \\
\quad Coord. & 61.3 & 0.0 & 8.4 & 0.3 & 41.8 & 92.1 & 81.9 & 76.0 & 50.1 \\
\rowcolor{capRefGrey}\logoQ Qwen3.5-9B & 74.4 & 89.1 & 75.6 & 83.1 & 67.3 & 95.6 & 84.7 & 89.3 & 82.6 \\
\quad JSON & 80.2 & 2.8 & 77.3 & 78.2 & 86.6 & 95.0 & 85.2 & 82.0 & 84.1 \\
\quad Coord. & 78.4 & 0.0 & 2.5 & 8.4 & 48.2 & 42.8 & 62.8 & 0.5$^{*}$ & 27.5 \\
\bottomrule
\end{tabular}}
\begin{minipage}{\textwidth}\centering
\usebox{\fxTabletabst}
\par\vspace{3pt}
{\footnotesize\raggedright Grey: released models; other rows: one-epoch pointing-only fine-tunes. Coord.: coordinate tokens with our decoder; JSON: greedy. The Gemma~4 E2B and Qwen3.5-2B coordinate-token rows are in Table~\ref{tab:capability}. Point: PointArena; Det.: RefCOCOg boxes; Qu.: RealWorldQA; Text: TextVQA; Capt.: Flickr30k captions (CIDEr-D $\times$100); Math: GSM8K; Ins.: IFEval; Tools: BFCL; Avg.: arithmetic mean of Qu., Text, Capt., Math, Ins. and Tools, rounded to one decimal; Point and Det. are excluded. $^{*}$Call set only: the model almost never calls a tool.\par}
\end{minipage}
\caption{General skills of released models and their JSON or coordinate-token fine-tunes. Scores are percentages (higher is better), except captions (CIDEr-D $\times$100).}
\label{tab:s-t5}
\end{table}

\FloatBarrier

\end{document}